\documentclass[final,12pt]{colt2026} 

\usepackage{float}
\usepackage{caption}
\renewenvironment{proof}[1][\proofname]
  {\par\noindent{\bfseries\upshape #1\ }}
  {\jmlrQED}
\AtBeginDocument{%
  \setlength{\abovedisplayskip}{6pt}%
  \setlength{\belowdisplayskip}{6pt}%
}

\title[Learning with Erasures]{Learning with Erasures}
\usepackage{mylatexstyle}

\coltauthor{%
 \Name{Yiwen Kou} \Email{evankou@cs.ucla.edu}\\
 \addr University of California, Los Angeles, Los Angeles, CA, USA
 \AND
 \Name{Yimeng Wang} \Email{kobewang1359@cs.ucla.edu}\\
 \addr University of California, Los Angeles, Los Angeles, CA, USA
 \AND
 \Name{Raghu Meka} \Email{raghum@cs.ucla.edu}\\
 \addr University of California, Los Angeles, Los Angeles, CA, USA
}

\begin{document}

\editors{}
\maketitle
\thispagestyle{empty}

\begin{abstract}%
We study \emph{learning with erasures}, where each training sample reveals its label and a random subset of its input coordinates. Each coordinate is retained independently with probability $q$, and the goal is to predict on fully observed inputs. Which concept classes can be learned from polynomially many such samples, and which admit polynomial-time algorithms? We answer these questions for halfspaces with margin $\gamma$ on the unit ball in $\RR^d$. For fixed $q\in(0,1)$ and constant accuracy and confidence, we show that the distribution-free sample complexity is $\exp(\Theta_q(\min\{d,1/\sqrt{\gamma}\}))$. We give a proper learner with running time polynomial in the dimension and sample size, and prove a matching statistical lower bound against computationally unrestricted, possibly improper learners. The algorithm uses a low-degree convex polynomial loss with unbiased gradient estimates from erased samples. The lower bound combines moment matching with contraction of Hermite components under coordinate erasure. In contrast, we show that access to independent, fully observed unlabeled samples from the same input distribution removes this exponential cost. Our algorithm uses $O_q(1/\gamma^2)$ erased labeled samples and the same number of clean unlabeled samples.
\end{abstract}

\begin{keywords}%
Learning with erasures, halfspaces, margin-based learning, sample complexity, semi-supervised learning.
\end{keywords}

\section{Introduction}

We study \emph{learning with erasures}, a variant of PAC learning in which the learner sees the label of each training example but only a random subset of its input coordinates. The goal is to predict the labels of fully observed inputs drawn from the same distribution.

Formally, let $\cC$ be a class of functions from $\RR^d$ to $\{\pm1\}$. Each example is generated by drawing $\xb$ independently from an unknown distribution $\cD$ and setting $y=f^*(\xb)$ for an unknown target $f^*\in\cC$. The learner observes
\begin{align*}
    (\mb,\zb,y),\qquad\zb=\mb\odot\xb,\qquad m_1,\cdots,m_d\overset{\text{i.i.d.}}{\sim}\operatorname{Bernoulli}(q),
\end{align*}
where the retention probability $q\in(0,1]$ is known. A fresh mask $\mb$ is drawn independently of $(\xb,y)$ for each example. The mask tells the learner which zeros in $\zb$ correspond to erasures. Given $\epsilon,\delta\in(0,1)$, the learner must output, with probability at least $1-\delta$, a hypothesis $h$ satisfying $\Pr_{\xb\sim\cD}[h(\xb)\neq f^*(\xb)]\leq\epsilon$.

Keeping only complete examples reduces the problem to ordinary PAC learning, but each example is complete with probability only $q^d$. Avoiding this exponential cost requires using the information in incomplete examples. We ask: For fixed $q\in(0,1)$, which concept classes can we learn from polynomially many examples by combining partial observations? When can we do so in polynomial time?

We study these questions for halfspaces $f(\xb)=\sign(\langle\wb,\xb\rangle)$. Consider first the simpler problem of fitting the linear score $\langle\wb,\xb\rangle$ under squared loss. Its risk depends only on $\EE[\xb\xb^\top]$, $\EE[y\xb]$, and $\EE[y^2]$, each entry of which involves at most two input coordinates \citep{cesa2011efficient,NEURIPS2020_972ededf}. More generally, each monomial in the squared loss of a degree-$k$ polynomial involves at most $2k$ distinct input coordinates where we can obtain an unbiased estimate with correction factor at most $q^{-2k}$.

The same argument does not immediately extend to classification, since the sign of a linear score need not be a low-degree polynomial. One way to make polynomial regression effective is to exploit structure in the input distribution. For instance, with fully observed examples, polynomial regression learns halfspaces efficiently  under discrete or continuous product distributions \citep{blais2010polynomial}. In particular, under uniform distribution on $\{\pm1\}^d$, \cite{de2014nearly} learn halfspaces in polynomial time by requesting one coordinate per labeled example, where each request can be simulated in our model by waiting until that coordinate survives. For Gaussian distribution $\xb\sim\cN(\zero,\Ib_d)$ and a unit separator $\wb^*$, the correlation vector $\EE[y\xb]=\sqrt{2/\pi}\wb^*$ identifies the separator \citep{diakonikolas2018learning} which can be estimated directly from erased samples by $\EE[y\zb/q]$.

For general input distributions, the same estimator remains unbiased. However, the correlation vector $\EE[y\xb]$ need not itself be a separating direction. With fully observed inputs, the perceptron \citep{rosenblatt1958perceptron} uses the vectors $y\xb$ more selectively. It adds $y\xb$ to its current weight vector only when it  misclassifies $\xb$. A geometric margin guarantees that every such update makes progress. Specifically, we suppose $\cD$ is supported on the Euclidean unit ball in $\RR^d$ and some unit vector $\wb^*$ satisfies
\begin{align*}
    y=\sign(\langle\wb^*,\xb\rangle),\qquad y\langle\wb^*,\xb\rangle\geq\gamma,
\end{align*}
where $\gamma>0$ is known. Each update then increases $\langle\wb^*,\wb_t\rangle$ by at least $\gamma$, leading to a sample bound polynomial in $1/\gamma$ and $1/\epsilon$ and independent of $d$ \citep{freund1998large}.

Under erasures, we can still estimate the update vector $y\xb$ without bias, but we may no longer be able to tell whether the current classifier made a mistake. Could a different algorithm retain the perceptron’s polynomial dependence on the inverse margin? Our first result rules this out even with unlimited computation. For simplicity, we state our results for fixed retention probability $q\in(0,1)$ and constant accuracy and confidence. The formal statements in Sections~\ref{sec3}, \ref{sec4}, and \ref{sec5} give the full dependence on these parameters.

\begin{theorem}[Erased labeled examples, informal]\label{thm:informal-erased}
The distribution-free sample complexity of learning margin-$\gamma$ halfspaces from erased labeled examples is
\begin{align*}
    N=\exp(\Theta_q(\min\{d,1/\sqrt{\gamma}\})).
\end{align*}
A proper learner achieves the upper bound in time $\operatorname{poly}(d,N)$. The lower bound holds for computationally unrestricted learners that may output arbitrary classifiers.
\end{theorem}

In particular, when $\gamma\leq d^{-2}$, waiting for complete examples is optimal up to constant factors in the exponent. For larger margins, partial observations can substantially reduce the sample complexity, although it still grows superpolynomially in the inverse margin. 

For the upper bound, we construct a convex polynomial loss of degree $O(1/\sqrt{\gamma})$ that assigns a loss of at least one to mistakes and a small loss to examples classified correctly with margin $\gamma$ or more. Applying the same monomial correction as in polynomial regression gives bounded, unbiased gradient estimates, allowing us to minimize the risk by projected stochastic gradient descent. For the matching lower bound, we construct two learning problems with margin $\gamma$ that assign opposite labels to a common set of inputs of constant probability. For each label, the conditional input distributions match moments through degree $\Theta_q(1/\sqrt{\gamma})$. Moment matching thus cancels the low-degree terms in a Hermite expansion, those least affected by erasure. Erasure contracts the remaining terms, making the two distributions of observed examples exponentially close in total variation.

Does efficient learning require observing a complete input and its label together? Recall that erased labeled examples already let us estimate the correlation between the label and each individual coordinate. Could we obtain the remaining information by observing how the coordinates vary together, even without their labels? Our second result shows that access to independent, fully observed unlabeled examples from the same input distribution $\cD$ suffices to restore polynomial sample complexity.

\begin{theorem}[Clean unlabeled and erased labeled examples, informal]\label{thm:informal-clean}
A proper learner uses $N=O_q(1/\gamma^2)$ erased labeled examples and $N$ clean unlabeled examples to learn margin-$\gamma$ halfspaces in $O(dN)$ time.
\end{theorem}

To see why these two sources suffice, recall that for Gaussian inputs $\EE[y\xb]$ points in the direction of $\wb^*$. For general $\cD$, $\EE[y\xb]$ need not identify the separator on its own. However, it captures all the dependence on the labels in the convex risk
\begin{align*}
    L(\wb)=\EE_{\xb\sim\cD}\max\{\gamma,|\langle\wb,\xb\rangle|\}-\langle\wb,\EE[y\xb]\rangle.
\end{align*}
Clean unlabeled examples let us estimate the first term directly, while erased labeled examples suffice to estimate $\EE[y\xb]$. Since $L(\wb^*) = 0$ and every mistake incurs loss at least $\gamma$, minimizing this risk suffices for classification.

We review related work in Section~\ref{sec2} and then prove Theorem~\ref{thm:informal-erased} in two steps. Section~\ref{sec3} presents our algorithm for learning from erased labeled examples, and Section~\ref{sec4} establishes the matching lower bound at constant accuracy. Section~\ref{sec5} shows how clean unlabeled examples restore polynomial sample complexity, proving Theorem~\ref{thm:informal-clean}. We conclude with open questions in Section~\ref{sec6}. The appendices contain the deferred proofs.

\paragraph{Notation.} We write $[d]=\{1,\ldots,d\}$. We use lowercase letters and lowercase boldface letters to denote scalars and vectors. For vectors, $\langle\cdot,\cdot\rangle$ and $\|\cdot\|_2$ denote the Euclidean inner product and norm. The symbol $\odot$ denotes multiplication coordinate by coordinate. Let $\mathbb B_d=\{x\in\RR^d:\|\xb\|_2\leq1\}$, and let $\Pi_{\mathbb B_d}$ denote Euclidean projection onto $\mathbb B_d$. For $A\subseteq[d]$, $\xb_A=(x_i)_{i\in A}$ denotes the coordinate restriction. For $\balpha\in\ZZ_{\geq0}^d$, write $\xb^{\balpha}=\prod_{i:\alpha_i>0}x_i^{\alpha_i}$. Logarithms are natural unless a base is specified. Subscripts in $O_q$, $\Omega_q$, and $\Theta_q$ indicate that the hidden constants may depend only on $q$.

\section{Related work}\label{sec2}

\paragraph{Learning halfspaces under noise.} A central question in learning theory is how noise affects the statistical and computational complexity of learning halfspaces. Under random classification noise and Massart noise, polynomially many examples suffice to learn margin halfspaces when the noise rate is bounded away from $1/2$ \citep{pmlr-v195-diakonikolas23a,NEURIPS2024_a178bd94}. Even in the agnostic setting, polynomially many examples suffice to compete with the best margin error, although achieving this guarantee efficiently is computationally challenging \citep{NEURIPS2019_3557a86d}. A common feature of these models is that fully observed inputs allow the learner to identify examples on which candidate halfspaces disagree, regardless of how their labels are generated. Like classical random attribute noise \citep{10.1007/BF01300374}, erasures corrupt the inputs while preserving their labels. Even though the locations of erased coordinates are known, erasures can conceal the disagreement between candidate halfspaces. Our results show that this loss of information can increase the sample complexity from polynomial to exponential, even in the realizable setting with a margin.

\paragraph{Learning from partial observations.} Prior work considers both classification with incomplete test inputs \citep{hazan2015classification,lobo2024primer} and, as here, classification with missing coordinates only at training time \citep{sell2024nonparametric}. When the learner chooses which coordinates to inspect \citep{BENDAVID1998277,cesa2011efficient,hazan2012linear}, one coordinate per labeled example suffices to learn halfspaces at fixed accuracy on the uniform Boolean cube \citep{de2014nearly}. For general distributions, a hard cap on the number of observed coordinates can make distinct problems indistinguishable \citep{bullins2016limits}. Under independent erasures, one can often estimate gradients without waiting for complete examples, which occur with probability $q^d$. For logistic regression, an alternative to stochastic EM \citep{JIANG2020106907} and imputation \citep{verchand2024high} uses an exponential loss that factors across coordinates \citep{choudhury2026assumption}. The same factorization yields unbiased gradient estimates for Ising graph recovery \citep{goel2019learning}, since each spin is conditionally logistic given the others. In linear regression, the squared-loss gradient depends only on $\EE[\xb\xb^\top]$ and $\EE[y\xb]$. Each entry admits an unbiased estimate using at most two input coordinates \citep{loh2011high}. More generally, in polynomial regression, a monomial involving $s$ distinct coordinates survives with probability $q^s$. Weighting each surviving monomial by $q^{-s}$ thus gives an unbiased gradient estimate \citep{NEURIPS2020_972ededf}. This motivates our construction of a low-degree convex polynomial loss for halfspaces, since degree $k$ bounds each correction factor by $q^{-k}$. Our lower bound matches low-degree moments across two problems that require conflicting predictions. Erasures suppress the remaining differences, making the observed distributions exponentially close.

\paragraph{Clean unlabeled data.} Unlabeled inputs can improve estimation in linear regression with missing covariates \citep{wang2019rate,risebrow2026semi}. Unlabeled data have also been used for inference in generalized linear models with blocks of missing covariates \citep{li2024adaptive,11115143}. A closer algorithmic precedent is the locally private halfspace learner of \cite{daniely2019locally}, which separates label correlations from queries about the input distribution. Applying the loss factorization of \cite{pmlr-v48-patrini16} to a scaled double-hinge loss \citep{pmlr-v37-plessis15}, we need only $\EE[y\xb]$ from erased labeled examples. Clean inputs let us estimate the nonlinear term directly, removing the exponential dependence on $1/\sqrt{\gamma}$.

\section{Learning from erased labeled samples}\label{sec3}
Erasures can hide whether a perceptron update is needed. We construct a convex loss whose gradient on the clean example can be estimated without bias from the observed coordinates. The norm of the estimate is bounded independently of the dimension.

We use the following model throughout Sections~\ref{sec3}, \ref{sec4}, and \ref{sec5}. Let $\cD$ be an unknown distribution supported on $\mathbb B_d$. For an unknown unit vector $\wb^*\in\RR^d$, the clean label satisfies
\begin{align}
    y=\sign(\langle\wb^*,\xb\rangle), \qquad y\langle\wb^*,\xb\rangle\geq\gamma.\label{assumption}
\end{align}

We observe $\bxi=(\mb,\zb,y)$, where $\zb=\xb\odot\mb$, $\mb\in\{0,1\}^d$ and the coordinates of $\mb$ are independent $m_i\sim\operatorname{Bernoulli}(q)$ variables, independent of $(\xb,y)$. The parameters $q,\gamma\in(0,1]$ are known. Predictions are evaluated on fully observed inputs, and we write $\operatorname{err}_{\cD}(\wb)=\Pr_{\xb\sim\cD}[\sign(\langle\wb,\xb\rangle)\neq y]$.

\begin{theorem}[Learning from erased labeled samples]\label{thm:erased}
Under \eqref{assumption}, for every $\epsilon,\delta\in(0,1/2]$, there is an algorithm that outputs $\hat{\wb}\in\mathbb{B}_d$ satisfying $\operatorname{err}_{\cD}(\hat{\wb})\leq\epsilon$ with probability at least $1-\delta$, using
\begin{align*}
    N=(C/q)^{O(\gamma^{-1/2}\log(1/\epsilon))}\log(1/\delta)
\end{align*}
erased labeled samples, where $C$ is a universal constant. Its running time is $d^2\cdot\mathrm{poly}(N,\log(1/\delta))$. 
\end{theorem}

\subsection{A low-degree convex loss}
The starting point is that every monomial admits an unbiased correction for missing coordinates. For a multi-index $\balpha\in\ZZ_{\geq0}^d$, let $S_{\balpha}=\{i:\alpha_i>0\}$. Then the observable quantity
\begin{align}
    \widehat{\xb^{\balpha}}
    =q^{-|S_{\balpha}|}\prod_{i\in S_{\balpha}}(m_i x_i)^{\alpha_i}\label{eq:estimator}
\end{align}
is an unbiased estimator of $\xb^{\balpha}$. Each degree-$j$ term incurs a correction factor of at most $q^{-j}$. To keep the gradient estimates small, we must control both the degree of the loss and the size of its coefficients.

Following the convex-surrogate approach to classification \citep{bartlett2006convexity}, we seek a convex polynomial $\ell$ on the signed margin $t=y\langle\wb,\xb\rangle\in[-1,1]$ satisfying
\begin{align}
    \ell(t)\geq\ind\{t\leq0\}\quad\forall t\in[-1,1],
    \qquad\sup_{t\in[\gamma,1]}\ell(t)\leq\epsilon/16,\label{eq:erased-surrogate-properties}
\end{align}
which penalizes nonpositive margins while becoming small once the margin exceeds $\gamma$.
Then $L(\wb)=\mathbb{E}_{\xb\sim\cD}[\ell(y\langle\wb,\xb\rangle)]$ is convex on $\mathbb{B}_d$, and the margin assumption gives
\begin{align*}
    \operatorname{err}_{\cD}(\wb)\leq L(\wb),\qquad L(\wb^*)\leq\epsilon/16.
\end{align*}
Thus, it suffices to find $\hat{\wb}$ with $L(\hat{\wb})\leq L(\wb^*)+\epsilon/2$.

On negative margins, \eqref{eq:erased-surrogate-properties} imposes only a lower bound. A decreasing loss with $\ell(0)=1$ satisfies it automatically. We can therefore focus on how fast the loss decays on $[0,1]$, where zero is an endpoint. To ensure convexity on all of $[-1,1]$, we integrate a nonnegative polynomial $R$ twice and normalize at zero:
\begin{align*}
    \ell(t)=\frac{1}{B}\int_t^1(u-t)R(u)du,\qquad B=\int_0^1 uR(u)du.
\end{align*}
This gives $\ell''=R/B\geq0$, $\ell'\leq 0$, and $\ell(0)=1$. Since $\ell(\gamma)\leq B^{-1}\int_{\gamma}^1uR(u)du$, it suffices to concentrate the mass of $uR(u)$ near zero.

\begin{figure}
    \centering
    \includegraphics[width=1.0\linewidth]{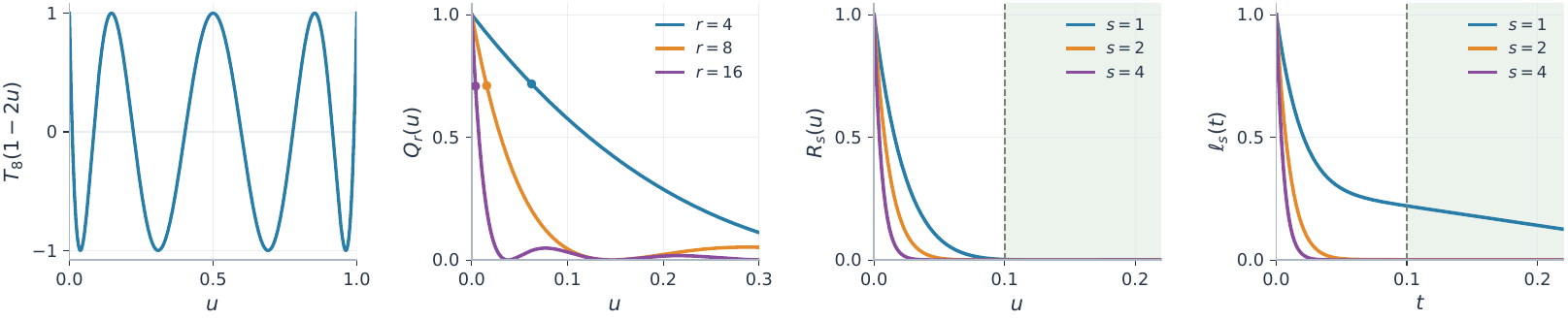}
    \caption{The shifted Chebyshev polynomial $T_8(1-2u)$ and the resulting polynomial $Q_r$ appear on the left. Dots mark $u=r^{-2}$. The last two plots show the unnormalized curvature $R_s=Q_8^{2s}$ and the loss $\ell_s$ obtained by integrating twice and normalizing at zero. Dashed lines mark $\gamma=0.1$.}
    \label{fig:chebyshev-loss}
\end{figure}

The degree-$r$ Chebyshev polynomial $T_r$ of the first kind varies on the scale $r^{-2}$ near an endpoint \citep{klivans2008learning,kopotun2016yet}.  We set
\begin{align*}
    Q_r(u)=\frac{1-T_r(1-2u)}{2r^2 u},\qquad Q_r(0)=1,\qquad R(u)=Q_r(u)^{2s}.
\end{align*}
The parameter $r$ controls the width of the peak of $Q_r$ in Figure~\ref{fig:chebyshev-loss}. Choosing $r=\Theta(\gamma^{-1/2})$ ensures that $Q_r$ is bounded below by a positive constant near zero and by a strictly smaller constant from above on $[\gamma,1]$. Raising $Q_r$ to the power $2s$ amplifies this separation while keeping $R$ nonnegative on $[-1,1]$. Consequently, taking $s=O(\log(1/\epsilon))$ makes the weighted mass beyond $\gamma$ an $O(\epsilon)$ fraction of the total mass, as shown in Appendix~\ref{app:A.1}. The resulting loss $\ell(t)=\sum_{j=0}^k c_jt^j$ satisfies 
\begin{align}
    k=2s(r-1)+2=O\!\big(\gamma^{-1/2}\log(1/\epsilon)\big),\qquad\sum_{j=0}^k|c_j|\leq C_0^k\label{eq:erased-degree-coefficients}
\end{align}
for a universal constant $C_0$. 

\subsection{Bounded unbiased gradients and optimization}
Replace each input monomial in $\ell(y\langle\wb,\xb\rangle)$ by \eqref{eq:estimator} and differentiate the corrected loss with respect to $\wb$. For every $\wb\in\mathbb{B}_d$, the estimator satisfies 
\begin{align*}
    \EE_{\bxi}[\hat{\gb}(\wb;\bxi)]=\nabla L(\wb),\qquad\|\hat{\gb}(\wb;\bxi)\|_2\leq G:=k\sum_{j=0}^k|c_j|q^{-j}\leq k(C_0/q)^k.
\end{align*}
The estimates can be evaluated in $O(d^2k^2)$ arithmetic operations per example. The estimator formulas and their analysis are given in Appendix~\ref{app:A.2}. 

Since $L$ is convex, we therefore run projected stochastic gradient descent (SGD) from $\wb_1=\zero$, using one fresh erased sample at each iteration:
\begin{align*}
    \wb_{t+1}=\Pi_{\mathbb{B}_d}\big(\wb_t-\eta\hat{\gb}_t(\wb_t;\bxi_t)\big),\qquad\hat{\wb}=\frac{1}{N}\sum_{t=1}^{N}\wb_t.
\end{align*}
With $\eta=(G\sqrt N)^{-1}$, the averaged-SGD guarantee \citep{nemirovski2009robust} gives, with probability at least $1-\delta$,
\begin{align*}
    L(\hat{\wb})-L(\wb^*)\leq CG\sqrt{\frac{\log(1/\delta)}{N}}\leq\epsilon/2,
\end{align*}
by taking $N=O(G^2\epsilon^{-2}\log(1/\delta))$. Hence $\operatorname{err}(\hat{\wb})\leq\epsilon$. Substituting \eqref{eq:erased-degree-coefficients} gives the sample bound in Theorem~\ref{thm:erased}. The total running time is $O(d^2k^2 N)$. The full argument appears in Appendices~\ref{app:A.3},~\ref{app:A.4}, and~\ref{app:A.5}.

\section{An exponential sample lower bound}\label{sec4}

For fixed $q\in(0,1)$, the sample bound in Section~\ref{sec3} grows exponentially in $1/\sqrt{\gamma}$ even at constant accuracy and confidence. We show that this dependence is unavoidable in sufficiently high dimension. We construct two halfspaces that disagree on a region of constant probability under both input laws. Conditional on either label, the input moments agree through degree $\Theta_q(\gamma^{-1/2})$. Erasures make the remaining differences exponentially hard to detect.

\begin{theorem}[Erased-sample lower bound]\label{thm:lower-bound}
For fixed $q\in(0,1)$, there exist constants $c_q,C_q,\gamma_q>0$ such that for every $0<\gamma\leq\gamma_q, 0<\epsilon\leq1/16,0<\delta\leq1/3$ and $d\geq C_q\gamma^{-1/2}$, any algorithm that learns every distribution satisfying \eqref{assumption} to clean classification error at most $\epsilon$, with probability at least $1-\delta$, requires
\begin{align*}
    N\geq c_q\epsilon^{-1}\exp(c_q\gamma^{-1/2})\log(1/\delta)
\end{align*}
erased labeled samples. The algorithm may be randomized and improper, and its computation is unrestricted.
\end{theorem}

Each example is complete with probability $q^d$, and $O(d)$ complete examples suffice at constant accuracy and confidence. Combining this strategy with Theorems~\ref{thm:erased} and~\ref{thm:lower-bound} gives the following tight sample complexity in terms of both the dimension and the margin.

\begin{corollary}[Dimension and margin]\label{cor}
For fixed $q\in(0,1)$, sufficiently small constant $\epsilon,\delta$, and sufficiently large $s=\min\{d,\gamma^{-1/2}\}$, the worst-case sample complexity of learning from erased labeled examples is $N=\exp(\Theta_q(s))$. A proper learner achieves the upper bound in time $\operatorname{poly}(d,N)$. The lower bound holds for arbitrary learners.
\end{corollary}

For the lower bound, applying Theorem~\ref{thm:lower-bound} with $\gamma'=(C_q/s)^2$ gives the desired dependence on both parameters. We defer the details to Appendix~\ref{app:B}.

\subsection{From learning to testing}
Let $\cP_i$ be the clean law of $(\xb,y)$ in problem $i\in\{0,1\}$ and $\cQ_i$ for the corresponding law of $(\mb,\mb\odot\xb,y)$. Suppose both input distributions contain the same component of mass $\alpha>1/4$, labeled $+1$ in one problem and $-1$ in the other. On each input from this component, every classifier makes error in one of the two problems. Hence
\begin{align}
    \operatorname{err}_{\cP_0}(f)+\operatorname{err}_{\cP_1}(f)\geq\alpha,\qquad\operatorname{err}_{\cP_i}(f)=\Pr_{\cP_i}[f(\xb)\neq y].\label{ineq:conflict}
\end{align}
By \eqref{ineq:conflict}, no classifier can achieve error below $\alpha/2$ on both problems. A successful learner therefore yields a test for distinguishing $\cQ_0$ from $\cQ_1$, by checking which label its output predicts more frequently on the common input component. Our goal is therefore to make $\operatorname{TV}(\cQ_0,\cQ_1)$ exponentially small while preserving this disagreement. In our construction, both problems have uniformly distributed labels. Writing $\cQ_{i,y}$ for the conditional law of $(\mb,\mb\odot\xb)$ given $Y=y$ under problem $i$, we have
\begin{align*}
    \operatorname{TV}(\cQ_0,\cQ_1)=\frac{1}{2}\sum_{y\in\{\pm1\}}\operatorname{TV}(\cQ_{0,y},\cQ_{1,y}).
\end{align*}
It thus suffices to make the erased input distributions indistinguishable conditional on each label. To achieve this, we match the low-degree moments of the corresponding clean conditional distributions and exploit the contraction of higher-degree components under erasures.

\subsection{Matching moments while preserving an atom}
We encode the disagreement in a single atom. We seek two laws $\mu_{+},\mu_{-}$ on nonnegative integers with matching moments through degree $K$, such that only $\mu_{+}$ assigns mass to zero and this mass is bounded below independently of $K$.

Following the quadratic spacing used in dual polynomial constructions \citep{spalek2008dual,v012a016}, we apply Lagrange interpolation on $H_K=\{0,1\}\cup\{4i^2:1\leq i\leq K\}$ which provides weights $\{c_h\}_{h\in H_K}$ satisfying
\begin{align}
    c_0=1,\qquad\sum_{h\in H_K}c_h p(h)=0\quad\forall p:\deg p\leq K,\qquad L:=\sum_{h\in H_K}|c_h|<4.\label{eq:Lagrange}
\end{align}
The positive and negative weights have equal total magnitude $L/2$. Normalizing them separately gives $\mu_{+}(h)=2\max\{c_h,0\}/L$ and $\mu_{-}(h)=2\max\{-c_h,0\}/L$. Thus $\mu_{+}(0)=2/L>1/2$ and $\mu_{-}(0)=0$. On $\cH_K=\{0,1\cdots,K+1\}$, the same construction would leave only $2^{-K}$ mass at zero \citep{pmlr-v49-diakonikolas16a}. Quadratic spacing keeps the mass above $1/2$ at the cost of extending the support to $4K^2$.

\subsection{Two separators with opposite labels on a common band}
The quadratic spacing of the support allows us to match $K$ moments while preserving a constant mass at zero, at the cost of extending the support to $4K^2$. Since we will scale these support points by $4\gamma$ to enforce the margin, we choose $K$ such that $\gamma K^2$ is sufficiently small. Set $n=2K$. In each auxiliary law $\tilde{\cP}_i$, draw a uniform label $Y\in\{\pm1\}$ and then draw $H$ according to Table~\ref{tab:construction}. 
\begin{table}[ht]
    \centering
    \begin{tabular}{c|cc}
         & $H\mid y=+1$ & $H\mid y=-1$  \\ \hline
        $\tilde{\cP}_0$ & $\mu_+$ & $\mu_-$ \\
        $\tilde{\cP}_1$ & $\mu_-$ & $\mu_+$
    \end{tabular}
    \vspace{-6pt}
    \caption{Swapping the two laws reverses the label at $H=0$ while preserving the first $K$ moments of $H$ conditional on either label.}
    \label{tab:construction}
\end{table}

\begin{figure}[h]
    \centering
    \vspace{-6pt}
    \includegraphics[width=0.75\linewidth]{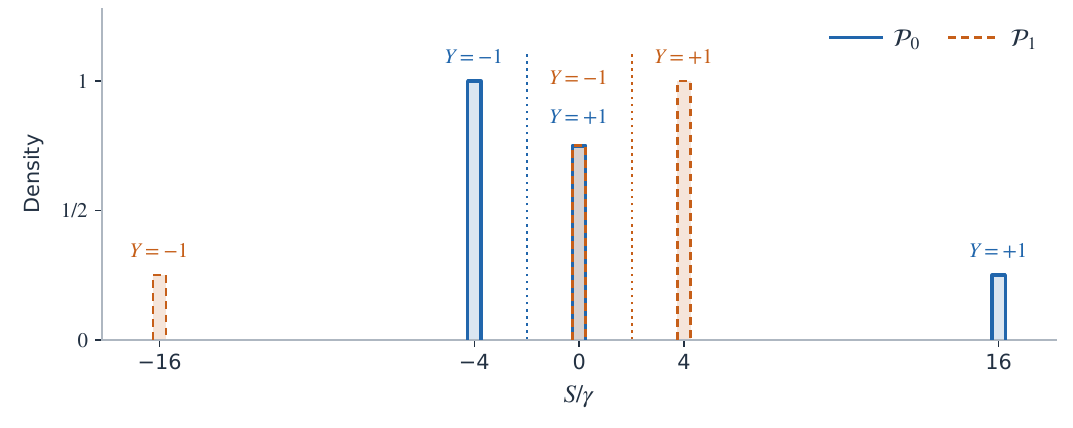}
    \vspace{-6pt}
    \caption{Densities of $S/\gamma$ for $K=1$. Here $\mu_{+}=\frac{3}{4}\delta_0+\frac{1}{4}\delta_4$ and $\mu_{-}=\delta_1$. The central band has mass $3/8$ under each law and carries opposite labels. Dotted lines mark the two decision boundaries.}
    \label{fig:parallel-bands}
\end{figure}

Set $\ab=(1,\cdots,1)/\sqrt{n}$ and $\tau=c/\sqrt{n}$ for a sufficiently small absolute constant $c>0$. We spread the signal uniformly across all coordinates and add Gaussian noise in the orthogonal complement of $\ab$. The choice of $\tau$ ensures that the noise has constant Euclidean norm with high probability. Draw $U\sim\mathrm{Unif}[-\gamma/4,\gamma/4]$ and $\bW\sim\cN(\zero,\tau^2(\Ib-\ab\ab^\top))$ independently of each other and of $(H,Y)$. Define
\begin{align*}
    S=4\gamma YH+U,\qquad \bV=S\ab+\bW,\qquad \bX=(1/2,\bV).
\end{align*}
Each value of $YH$ defines a band perpendicular to $\ab$ (Figure~\ref{fig:parallel-bands}). Adding $U$ gives $S$ a density while preserving moment matching. Since $\bW\perp\ab$, the clean input reveals $S=\langle\ab,\bV\rangle$.

The fixed coordinate $1/2$ lets two homogeneous halfspaces place their boundaries on opposite sides of the central band. For $b_{\gamma}=\sqrt{1-16\gamma^2}$, the unit vectors
\begin{align*}
    \wb_i=((-1)^i4\gamma,b_\gamma\ab)\qquad\text{give}\qquad\langle\wb_i,\bX\rangle=(-1)^{i}2\gamma+b_{\gamma}S.
\end{align*}
On $H=0$, both problems have the same input law since $S=U$, yet $Y=(-1)^i$ in problem $i$. This band has mass $1/L>1/4$ and $|S|\leq\gamma/4$. Elsewhere $YS\geq 15\gamma/4$. Since $b_\gamma\geq4/5$, both margins are at least $\gamma$.

Conditioning on $\|\bW\|_2\leq1/2$ gives the clean laws $\cP_i$. This leaves $(Y,H,U)$ unchanged and ensures $\|\bX\|_2\leq1$ since $|S|\leq 16\gamma K^2+\gamma/4<1/4$. Zero padding covers all $d\geq 2K+1$.

\subsection{How erasures hide the disagreement}
The cancellation $\langle\ab,\bW\rangle=0$ depends on seeing all coordinates. To see what survives a mask, we return to the unconditioned laws $\tilde{\cP}_i$. Let $A\subseteq[n]$ index the retained coordinates of $\cV$ and set $r_A=\|\ab_A\|_2^2=|A|/n$. Conditional on a nonempty $A$,
\begin{align*}
    \frac{\langle\ab_A,\bV_A\rangle}{\tau\sqrt{r_A}}\overset{d}{=}\sqrt{r_A}\frac{S}{\tau}+\sqrt{1-r_A}G,\qquad G\sim \cN(0,1),
\end{align*}
with $G$ independent of $S$ and $Y$. All directions orthogonal to $\ab_A$ contain only Gaussian noise, independent of this projection and common to both laws. If $A=\emptyset$, the observation laws coincide.

For each label $y$, let $f_y$ be the difference between the two conditional densities of $S/\tau$ relative to the standard Gaussian measure $\varphi$. Moment matching makes $f_y$ orthogonal to every polynomial of degree at most $K$, so its Hermite expansion starts at degree $K+1$ or higher. The channel acts on density ratios by the Ornstein–Uhlenbeck operator $T_{\sqrt{r_A}}$, which multiplies the degree-$j$ coefficient by $r_A^{j/2}$. Consequently, in $L^2(\varphi)$,
\begin{align*}
    \|T_{\sqrt{r_A}} f_y\|_2^2\leq r_A^{K+1}\|f_y\|_2^2,\qquad\EE_A[r_A^{K+1}]\leq\bigg(\frac{1+q}{2}\bigg)^K.
\end{align*}
Matching moments removes the terms that erasure attenuates least. The second bound follows by averaging over $|A|\sim\operatorname{Binomial}(2K,q)$. Similar moment matching and contraction idea is also used in \cite{8104048}.

\paragraph{Choosing the degree.} There is a cost to matching more moments. The outermost bands lie at distance $O(\gamma K^2)$ from zero, where the reference Gaussian of variance $\tau^2=\Theta(1/K)$ may have very small density. Appendix~\ref{app:B.3} bounds $\|f_y\|_2^2$ by $\frac{C}{\gamma\sqrt{K}}\exp(C\gamma^2 K^5)$. Averaging over masks and applying Cauchy–Schwarz gives
\begin{align*}
    \operatorname{TV}(\cQ_0,\cQ_1)\leq e^{-\Omega(K)}+\frac{C}{\sqrt{\gamma\sqrt{K}}}\exp\bigg(-\frac{1}{2}\beta_q K+CK(\gamma K^2)^2\bigg),\qquad\beta_q=\log\frac{2}{1+q}.
\end{align*}
The first term accounts for conditioning on $\|\bW\|_2\leq1/2$. Choosing $K=\lceil a_q/\sqrt{\gamma}\rceil$ with $a_q>0$ sufficiently small makes the positive term in the exponent at most $\beta_q K/4$, so $\operatorname{TV}(\cQ_0,\cQ_1)\leq\exp(-\Omega_q(\gamma^{-1/2}))$.

To obtain the dependence on accuracy, we adapt a classical PAC lower-bound construction \citep{ehrenfeucht1989general} by mixing both distributions with a common labeled example satisfying the margin condition under both separators. This scales the disagreement probability and the total variation distance between the erased observation laws by the same factor. Choosing this factor proportional to $\epsilon$ and applying a standard testing argument yields Theorem~\ref{thm:lower-bound}. We defer the details to Appendix~\ref{app:B.6}.

\section{Learning with clean unlabeled samples}\label{sec5}
The lower bound in Section~\ref{sec4} raises a natural question. Can access to fully observed unlabeled inputs overcome the exponential sample complexity of learning from erased labeled examples? We show that it can. Our key observation is that there exists a convex surrogate loss whose dependence on the labels is entirely captured by the first-order correlation $\EE[y\xb]$, which can be estimated efficiently under erasures. The remaining nonlinear term depends only on the input distribution and can therefore be estimated from clean unlabeled examples.

\begin{theorem}[Clean unlabeled and erased labeled samples]\label{thm:unlabeled}
For every $\epsilon,\delta\in(0,1/2]$, there is an algorithm that outputs $\hat{\wb}\in\mathbb{B}_d$ satisfying $\operatorname{err}_{\cD}(\hat{\wb})\leq\epsilon$ with probability at least $1-\delta$ using 
\begin{align*}
    N=O\bigg(\frac{1}{q\gamma^2\epsilon^2}\log\frac{1}{\delta}\bigg)
\end{align*}
clean unlabeled samples and $N$ erased labeled samples and $O(dN)$ time.
\end{theorem}

\subsection{A convex loss from unlabeled inputs and label correlations}
Fix $\wb\in\mathbb{B}_d$ and write $s=\langle\wb,\xb\rangle$. Our starting observation is that the absolute score $|s|$ is an upper bound on the signed margin $ys$, with equality whenever the prediction is correct. In fact,
\begin{align*}
    |s|-ys=2|s|\ind\{ys<0\}.
\end{align*}
Taking expectations gives
\begin{align*}
    \EE_{\xb\sim\cD}[|\langle\wb,\xb\rangle|]-\langle\wb,\bbb\rangle=2\EE[|s|\ind\{ys<0\}],\qquad \bbb:=\EE[y\xb].
\end{align*}
Thus, we can measure classification mistakes weighted by the magnitude of the score using two separately estimable quantities. The first depends only on the input distribution, while the second depends on the labels only through the first-order correlation $\bbb$.

This objective, however, assigns arbitrarily small penalties to mistakes near the decision boundary. Indeed, scaling any separator toward zero drives the objective to zero without changing its predictions. To overcome this issue, we exploit the margin assumption and replace $|s|$ by $\phi_\gamma(s)=\max\{\gamma,|s|\}$. This modification leaves the loss unchanged on examples with $|s|\geq\gamma$, while ensuring that every misclassified example incurs a loss of at least $\gamma$.

Formally, consider the convex loss
\begin{align*}
    \ell_\gamma(t)=\max\{\gamma,|t|\}-t.
\end{align*}
This is a rescaled double hinge loss \citep{pmlr-v37-plessis15} admitting the risk factorization of \cite{pmlr-v48-patrini16}. By the evenness of $\phi_\gamma$, its population risk satisfies
\begin{align}
    L(\wb):=\EE[\ell_\gamma(y\langle\wb,\xb\rangle)]=\EE_{\xb\sim\cD}[\phi_\gamma(\langle\wb,\xb\rangle)]-\langle\wb,\bbb\rangle.\label{eq:clean-loss}
\end{align}
Since $\ell_\gamma(t)\geq 0$ with equality if and only if $t\geq\gamma$, the margin assumption guarantees that $L(\wb^*)=0$. Consequently, the minimizers of $L$ are precisely the vectors that separate the data with margin at least $\gamma$ almost surely. Moreover, since every misclassified example incurs a loss of at least $\gamma$, we have \begin{align}
    L(\wb)\geq\gamma\cdot\operatorname{err}_{\cD}(\wb).\label{ineq:surrogate-loss}
\end{align}

This decomposition also explains how clean unlabeled inputs circumvent the lower bound in Section~\ref{sec4}. Recall that the two hard instances share the same label correlation $\bbb$, while the separator $\wb_0$ achieves margin at least $\gamma$ in problem $0$ and misclassifies the entire common band of mass $\alpha$ in problem $1$. Let $L_i$ denote the population risk in problem $i$. Since the linear terms in \eqref{eq:clean-loss} coincide, \eqref{ineq:surrogate-loss} implies
\begin{align*}
    \EE_{\xb\sim\cD_1}[\phi_\gamma(\langle\wb_0,\xb\rangle)]-\EE_{\xb\sim\cD_0}[\phi_\gamma(\langle\wb_0,\xb\rangle)]=L_1(\wb_0)-L_0(\wb_0)\geq\alpha\gamma.
\end{align*}
Thus, although the two input distributions agree on all moments through degree $K$, the two hard instances can be distinguished with $O(1/\gamma^2)$ clean unlabeled samples at constant confidence.

\subsection{Projected SGD with two sample streams}
We minimize \eqref{eq:clean-loss} over $\mathbb{B}_d$ by projected stochastic subgradient descent. A clean unlabeled input suffices to estimate a subgradient of the first term. For the second term, the degree-one case of \eqref{eq:estimator} gives $\EE[y\zb/q]=\bbb$. Thus only a linear function of the input requires an erasure correction.

At step $t$ we draw a fresh clean input $\xb_t'$ and an independent erased labeled example $(\mb_t,\zb_t,y_t)$, where $\zb_t=\mb_t\odot\xb_t$. For the marginal term we choose the scalar subgradient
\begin{align*}
    a_\gamma(s)=\sign(s)\ind\{|s|>\gamma\}\in\partial\phi_\gamma(s).
\end{align*}
Combining the two estimates gives the stochastic subgradient
\begin{align*}
    \hat{\gb}_t(\wb)=a_\gamma(\langle\wb,\xb_t'\rangle)\xb_t'-\frac{y_t\zb_t}{q}.
\end{align*}
Starting from $\wb_1=\zero$, we take $\eta=\sqrt{q}/(2\sqrt{N})$ and average the iterates \citep{nemirovski2009robust}:
\begin{align*}
    \wb_{t+1}=\Pi_{\mathbb{B}_d}\big(\wb_t-\eta\hat{\gb}_t(\wb_t)\big),\qquad\hat{\wb}=\frac{1}{N}\sum_{t=1}^{N}\wb_t.
\end{align*}
The averaged-SGD guarantee \citep{nemirovski2009robust} gives
\begin{align*}
    L(\hat{\wb})-L(\wb^*)\leq C\sqrt{\frac{\log(1/\delta)}{qN}}.
\end{align*}
Taking $N=O(q^{-1}\gamma^{-2}\epsilon^{-2}\log(1/\delta))$ gives
\begin{align*}
    \operatorname{err}_{\cD}(\hat{\wb})\leq\gamma^{-1} L(\hat{\wb})\leq\epsilon,
\end{align*}
with probability at least $1-\delta$ and proves the theorem. The concentration argument is deferred to the appendix.

\begin{remark}[Necessity of the margin assumption]
The polynomial sample complexity in Theorem~\ref{thm:unlabeled} relies on the margin assumption. Without a margin assumption, learning halfspaces requires $\Omega(q^{-d})$ erased labeled examples even with exact knowledge of the input distribution.

To see this, let $U_1,\ldots,U_{d-1}\overset{i.i.d.}{\sim}\operatorname{Unif}[-1,1]$ and let $S$ be an independent uniform sign. For $\eta\in(0,1)$, define $\xb=(U_1,\cdots,U_{d-1},-\sum_{i=1}^{d-1}U_i+\eta S)$. The two halfspaces with unit vectors $\pm\one/\sqrt{d}$ induce opposite labels $S$ and $-S$ on the same input distribution. Thus clean unlabeled examples provide no information about which target is correct. Incomplete labeled examples are also nearly uninformative: either the last coordinate is erased, leaving the observed coordinates independent of $S$, or the uncertainty introduced by a single missing coordinate overwhelms the signal $\eta S$. Taking $\eta=q^d$ yields the claimed lower bound, as shown in Appendix~\ref{app:margin-free}.
\end{remark}

\section{Conclusion and future work}\label{sec6}

We establish a sharp separation between learning margin halfspaces with and without clean unlabeled examples. For fixed retention probability $q\in(0,1)$ and constant accuracy and confidence, the distribution-free sample complexity decreases from $\exp(\Theta_q(\min\{d,\gamma^{-1/2}\}))$ to $O_q(\gamma^{-2})$ examples of each kind. To understand why clean unlabeled examples help, recall that the two hard instances in our lower bound have identical label correlations $\EE[y\xb]$ yet require conflicting predictions. Our algorithm shows that these correlations become sufficient for efficient learning once the learner can independently estimate the nonlinear component of a suitable convex risk from clean unlabeled inputs.

A natural next step is to understand whether a similar separation holds for logistic regression. The logistic risk admits the same decomposition,
\begin{align*}
    L_{\log}(\wb)=\EE\big[\log(2\cosh(\langle\wb,\xb\rangle/2))\big]-\frac{1}{2}\langle\wb,\EE[y\xb]\rangle,
\end{align*}
so our algorithmic approach extends directly. The lower bound, however, relies on the sensitivity of classification error to small perturbations of the score near the decision boundary. In contrast, if we retain the two input distributions from Section~\ref{sec4} and generate labels according to $\Pr_i(Y=1\mid \bX=\xb)=\sigma(\langle\wb_i,\xb\rangle)$, the two scores differ by at most $4\gamma$. By smoothness of the logistic risk, their midpoint achieves excess risk at most $\gamma^2/2$ under both models. Determining the extent to which clean unlabeled examples improve the sample complexity of logistic regression under erasures remains an interesting open problem.

More generally, our results suggest asking when efficient learning algorithms for fully observed data can be adapted to the erasure model with clean unlabeled examples. For binary labels, every statistical query decomposes as
\begin{align*}
    \EE[\psi(\xb,y)]=\EE[a(\xb)]+\EE[y h(\xb)].
\end{align*}
Clean unlabeled examples suffice to estimate the first term, leaving the challenge of estimating label correlations under erasures. Efficient SQ learnability alone, however, is insufficient. For example, distinguishing parity from its negation under the uniform Boolean distribution requires only a single correlational query with fully observed data, yet requires exponentially many erased examples, even with unlimited clean unlabeled data. Our halfspace algorithm circumvents this difficulty by constructing a convex surrogate whose label dependence is captured entirely by first-order correlations. This raises the broader question of which learning problems admit such a reformulation using efficiently estimable correlations.

\acks{YK, YW, and RM were supported in part by NSF EnCORE: Institute for Emerging CORE Methods in Data Science Award No.~2217033 and NSF AF: Small Award No.~2425350. The authors thank Gautum Chandrasekaran for valuable discussion. ChatGPT provided the main proofs underlying the results of this paper. We also used ChatGPT to assist in writing the manuscript.}

\bibliography{references}

@article{hazan2012linear,
  title={Linear regression with limited observation},
  author={Hazan, Elad and Koren, Tomer},
  journal={arXiv preprint arXiv:1206.4678},
  year={2012}
}

@article{loh2011high,
  title={High-dimensional regression with noisy and missing data: Provable guarantees with non-convexity},
  author={Loh, Po-Ling and Wainwright, Martin J},
  journal={Advances in neural information processing systems},
  volume={24},
  year={2011}
}

@inproceedings{NEURIPS2020_972ededf,
 author = {Sportisse, Aude and Boyer, Claire and Dieuleveut, Aymeric and Josse, Julie},
 booktitle = {Advances in Neural Information Processing Systems},
 editor = {H. Larochelle and M. Ranzato and R. Hadsell and M.F. Balcan and H. Lin},
 pages = {12957--12967},
 publisher = {Curran Associates, Inc.},
 title = {Debiasing Averaged Stochastic Gradient Descent to handle missing values},
 url = {https://proceedings.neurips.cc/paper_files/paper/2020/file/972ededf6c4d7c1405ef53f27d961eda-Paper.pdf},
 volume = {33},
 year = {2020}
}

@article{blumer1989learnability,
  title={Learnability and the Vapnik-Chervonenkis dimension},
  author={Blumer, Anselm and Ehrenfeucht, Andrzej and Haussler, David and Warmuth, Manfred K},
  journal={Journal of the ACM (JACM)},
  volume={36},
  number={4},
  pages={929--965},
  year={1989},
  publisher={ACM, New York, NY, USA}
}

@article{bullins2016limits,
  title={The limits of learning with missing data},
  author={Bullins, Brian and Hazan, Elad and Koren, Tomer},
  journal={Advances in Neural Information Processing Systems},
  volume={29},
  year={2016}
}

@inproceedings{freund1998large,
  title={Large margin classification using the perceptron algorithm},
  author={Freund, Yoav and Schapire, Robert E},
  booktitle={Proceedings of the eleventh annual conference on Computational learning theory},
  pages={209--217},
  year={1998}
}

@article{bartlett2006convexity,
  title={Convexity, classification, and risk bounds},
  author={Bartlett, Peter L and Jordan, Michael I and McAuliffe, Jon D},
  journal={Journal of the American Statistical Association},
  volume={101},
  number={473},
  pages={138--156},
  year={2006},
  publisher={Taylor \& Francis}
}

@article{kopotun2016yet,
  title={Yet another look at positive linear operators, q-monotonicity and applications},
  author={Kopotun, Kirill A and Leviatan, Dany and Prymak, Andriy and Shevchuk, Igor A},
  journal={Journal of Approximation Theory},
  volume={210},
  pages={1--22},
  year={2016},
  publisher={Elsevier}
}

@article{klivans2008learning,
  title={Learning intersections of halfspaces with a margin},
  author={Klivans, Adam R and Servedio, Rocco A},
  journal={Journal of Computer and System Sciences},
  volume={74},
  number={1},
  pages={35--48},
  year={2008},
  publisher={Elsevier}
}

@article{nemirovski2009robust,
  title={Robust stochastic approximation approach to stochastic programming},
  author={Nemirovski, Arkadi and Juditsky, Anatoli and Lan, Guanghui and Shapiro, Alexander},
  journal={SIAM Journal on optimization},
  volume={19},
  number={4},
  pages={1574--1609},
  year={2009},
  publisher={SIAM}
}

@article{spalek2008dual,
  title={A dual polynomial for OR},
  author={Spalek, Robert},
  journal={arXiv preprint arXiv:0803.4516},
  year={2008}
}

@article{v012a016,
 author = {Bun, Mark and Thaler, Justin},
 title = {Dual Polynomials for Collision and Element Distinctness},
 year = {2016},
 pages = {1--34},
 doi = {10.4086/toc.2016.v012a016},
 publisher = {Theory of Computing},
 journal = {Theory of Computing},
 volume = {12},
 number = {16},
 URL = {https://theoryofcomputing.org/articles/v012a016},
}

@article{bun2015dual,
  title={Dual lower bounds for approximate degree and Markov--Bernstein inequalities},
  author={Bun, Mark and Thaler, Justin},
  journal={Information and Computation},
  volume={243},
  pages={2--25},
  year={2015},
  publisher={Elsevier}
}

@InProceedings{pmlr-v49-diakonikolas16a,
  title = 	 {Optimal Learning via the Fourier Transform for Sums of Independent Integer Random Variables},
  author = 	 {Diakonikolas, I. and Kane, D. M. and Stewart, A.},
  booktitle = 	 {29th Annual Conference on Learning Theory},
  pages = 	 {831--849},
  year = 	 {2016},
  editor = 	 {Feldman, Vitaly and Rakhlin, Alexander and Shamir, Ohad},
  volume = 	 {49},
  series = 	 {Proceedings of Machine Learning Research},
  address = 	 {Columbia University, New York, New York, USA},
  month = 	 {23--26 Jun},
  publisher =    {PMLR},
  url = 	 {https://proceedings.mlr.press/v49/diakonikolas16a.html}
}

@article{sherstov2018power,
  title={The power of asymmetry in constant-depth circuits},
  author={Sherstov, Alexander A},
  journal={SIAM Journal on Computing},
  volume={47},
  number={6},
  pages={2362--2434},
  year={2018},
  publisher={SIAM}
}

@inproceedings{bun2018polynomial,
  title={The polynomial method strikes back: Tight quantum query bounds via dual polynomials},
  author={Bun, Mark and Kothari, Robin and Thaler, Justin},
  booktitle={Proceedings of the 50th Annual ACM SIGACT Symposium on Theory of Computing},
  pages={297--310},
  year={2018}
}

@inproceedings{sherstov2019near,
  title={Near-optimal lower bounds on the threshold degree and sign-rank of AC0},
  author={Sherstov, Alexander A and Wu, Pei},
  booktitle={Proceedings of the 51st Annual ACM SIGACT Symposium on Theory of Computing},
  pages={401--412},
  year={2019}
}

@INPROCEEDINGS{8104048,
  author={Diakonikolas, Ilias and Kane, Daniel M. and Stewart, Alistair},
  booktitle={2017 IEEE 58th Annual Symposium on Foundations of Computer Science (FOCS)}, 
  title={Statistical Query Lower Bounds for Robust Estimation of High-Dimensional Gaussians and Gaussian Mixtures}, 
  year={2017},
  volume={},
  number={},
  pages={73-84},
  doi={10.1109/FOCS.2017.16}}

@InProceedings{pmlr-v37-plessis15,
  title = 	 {Convex Formulation for Learning from Positive and Unlabeled Data},
  author = 	 {Plessis, Marthinus Du and Niu, Gang and Sugiyama, Masashi},
  booktitle = 	 {Proceedings of the 32nd International Conference on Machine Learning},
  pages = 	 {1386--1394},
  year = 	 {2015},
  editor = 	 {Bach, Francis and Blei, David},
  volume = 	 {37},
  series = 	 {Proceedings of Machine Learning Research},
  address = 	 {Lille, France},
  month = 	 {07--09 Jul},
  publisher =    {PMLR},
  url = 	 {https://proceedings.mlr.press/v37/plessis15.html}
}

@InProceedings{pmlr-v48-patrini16,
  title = 	 {Loss factorization, weakly supervised learning and label noise robustness},
  author = 	 {Patrini, Giorgio and Nielsen, Frank and Nock, Richard and Carioni, Marcello},
  booktitle = 	 {Proceedings of The 33rd International Conference on Machine Learning},
  pages = 	 {708--717},
  year = 	 {2016},
  editor = 	 {Balcan, Maria Florina and Weinberger, Kilian Q.},
  volume = 	 {48},
  series = 	 {Proceedings of Machine Learning Research},
  address = 	 {New York, New York, USA},
  month = 	 {20--22 Jun},
  publisher =    {PMLR},
  url = 	 {https://proceedings.mlr.press/v48/patrini16.html}
}

@article{freedman1975tail,
  title={On tail probabilities for martingales},
  author={Freedman, David A},
  journal={the Annals of Probability},
  pages={100--118},
  year={1975},
  publisher={JSTOR}
}

@article{ehrenfeucht1989general,
  title={A general lower bound on the number of examples needed for learning},
  author={Ehrenfeucht, Andrzej and Haussler, David and Kearns, Michael and Valiant, Leslie},
  journal={Information and Computation},
  volume={82},
  number={3},
  pages={247--261},
  year={1989},
  publisher={Elsevier}
}

@article{BENDAVID1998277,
title = {Learning with Restricted Focus of Attention},
journal = {Journal of Computer and System Sciences},
volume = {56},
number = {3},
pages = {277-298},
year = {1998},
issn = {0022-0000},
doi = {https://doi.org/10.1006/jcss.1998.1569},
url = {https://www.sciencedirect.com/science/article/pii/S0022000098915690},
author = {Shai Ben-David and Eli Dichterman}
}

@article{cesa2011efficient,
  title={Efficient Learning with Partially Observed Attributes.},
  author={Cesa-Bianchi, Nicolo and Shalev-Shwartz, Shai and Shamir, Ohad},
  journal={Journal of Machine Learning Research},
  volume={12},
  number={10},
  year={2011}
}

@article{de2014nearly,
  title={Nearly optimal solutions for the chow parameters problem and low-weight approximation of halfspaces},
  author={De, Anindya and Diakonikolas, Ilias and Feldman, Vitaly and Servedio, Rocco A},
  journal={Journal of the ACM (JACM)},
  volume={61},
  number={2},
  pages={1--36},
  year={2014},
  publisher={ACM, New York, NY, USA}
}

@inproceedings{goel2019learning,
  title={Learning ising models with independent failures},
  author={Goel, Surbhi and Kane, Daniel M and Klivans, Adam R},
  booktitle={Conference on Learning Theory},
  pages={1449--1469},
  year={2019},
  organization={PMLR}
}

@article{choudhury2026assumption,
  title={Assumption-lean logistic regression with missing covariates},
  author={Choudhury, Jyotishka Ray and Verchand, Kabir Aladin and Samworth, Richard J and Pananjady, Ashwin},
  journal={arXiv preprint arXiv:2610.07292},
  year={2026}
}

@article{wang2019rate,
  title={Rate optimal estimation and confidence intervals for high-dimensional regression with missing covariates},
  author={Wang, Yining and Wang, Jialei and Balakrishnan, Sivaraman and Singh, Aarti},
  journal={Journal of Multivariate Analysis},
  volume={174},
  pages={104526},
  year={2019},
  publisher={Elsevier}
}

@article{risebrow2026semi,
  title={Semi-supervised linear regression with missing covariates},
  author={Risebrow, Benedict M and Berrett, Thomas B},
  journal={arXiv preprint arXiv:2602.13729},
  year={2026}
}

@article{daniely2019locally,
  title={Locally private learning without interaction requires separation},
  author={Daniely, Amit and Feldman, Vitaly},
  journal={Advances in neural information processing systems},
  volume={32},
  year={2019}
}

@inproceedings{hazan2015classification,
  title={Classification with low rank and missing data},
  author={Hazan, Elad and Livni, Roi and Mansour, Yishay},
  booktitle={International conference on machine learning},
  pages={257--266},
  year={2015},
  organization={PMLR}
}

@article{lobo2024primer,
  title={A primer on linear classification with missing data},
  author={Lobo, Angel D Reyero and Ayme, Alexis and Boyer, Claire and Scornet, Erwan},
  journal={arXiv preprint arXiv:2405.09196},
  year={2024}
}

@article{sell2024nonparametric,
  title={Nonparametric classification with missing data},
  author={Sell, Torben and Berrett, Thomas B and Cannings, Timothy I},
  journal={The Annals of Statistics},
  volume={52},
  number={3},
  pages={1178--1200},
  year={2024},
  publisher={Institute of Mathematical Statistics}
}

@article{blais2010polynomial,
  title={Polynomial regression under arbitrary product distributions},
  author={Blais, Eric and O’Donnell, Ryan and Wimmer, Karl},
  journal={Machine learning},
  volume={80},
  number={2},
  pages={273--294},
  year={2010},
  publisher={Springer}
}

@inproceedings{diakonikolas2018learning,
  title={Learning geometric concepts with nasty noise},
  author={Diakonikolas, Ilias and Kane, Daniel M and Stewart, Alistair},
  booktitle={Proceedings of the 50th Annual ACM SIGACT Symposium on Theory of Computing},
  pages={1061--1073},
  year={2018}
}

@article{rosenblatt1958perceptron,
  title={The perceptron: a probabilistic model for information storage and organization in the brain.},
  author={Rosenblatt, Frank},
  journal={Psychological review},
  volume={65},
  number={6},
  pages={386},
  year={1958},
  publisher={American Psychological Association}
}

@article{JIANG2020106907,
title = {Logistic regression with missing covariates—Parameter estimation, model selection and prediction within a joint-modeling framework},
journal = {Computational Statistics \& Data Analysis},
volume = {145},
pages = {106907},
year = {2020},
issn = {0167-9473},
doi = {https://doi.org/10.1016/j.csda.2019.106907},
url = {https://www.sciencedirect.com/science/article/pii/S0167947319302622},
author = {Wei Jiang and Julie Josse and Marc Lavielle}
}

@article{verchand2024high,
  title={High-dimensional logistic regression with missing data: Imputation, regularization, and universality},
  author={Verchand, Kabir Aladin and Montanari, Andrea},
  journal={arXiv preprint arXiv:2410.01093},
  year={2024}
}

@article{li2024adaptive,
  title={Adaptive and efficient learning with blockwise missing and semi-supervised data},
  author={Li, Yiming and Wang, Ruoyu and Wei, Ying and Liu, Molei},
  journal={arXiv preprint arXiv:2405.18722},
  year={2024}
}

@ARTICLE{11115143,
  author={Wang, Ziyuan and Liu, Jin and Shao, Jun and Lian, Heng and Wang, Lei},
  journal={IEEE Transactions on Information Theory}, 
  title={Distributed Semi-Supervised Inference for Generalized Linear Models With Block-Wise Missing Covariates}, 
  year={2025},
  volume={71},
  number={10},
  pages={7815-7841},
  doi={10.1109/TIT.2025.3596304}}

@InProceedings{pmlr-v195-diakonikolas23a,
  title = 	 {Information-Computation Tradeoffs for Learning Margin Halfspaces with Random Classification Noise},
  author =       {Diakonikolas, Ilias and Diakonikolas, Jelena and Kane, Daniel M. and Wang, Puqian and Zarifis, Nikos},
  booktitle = 	 {Proceedings of Thirty Sixth Conference on Learning Theory},
  pages = 	 {2211--2239},
  year = 	 {2023},
  editor = 	 {Neu, Gergely and Rosasco, Lorenzo},
  volume = 	 {195},
  series = 	 {Proceedings of Machine Learning Research},
  month = 	 {12--15 Jul},
  publisher =    {PMLR},
  url = 	 {https://proceedings.mlr.press/v195/diakonikolas23a.html}
}

@inproceedings{NEURIPS2024_a178bd94,
 author = {Diakonikolas, Ilias and Zarifis, Nikos},
 booktitle = {Advances in Neural Information Processing Systems},
 doi = {10.52202/079017-2811},
 editor = {A. Globerson and L. Mackey and D. Belgrave and A. Fan and U. Paquet and J. Tomczak and C. Zhang},
 pages = {88605--88626},
 publisher = {Curran Associates, Inc.},
 title = {A Near-optimal Algorithm for Learning Margin Halfspaces with Massart Noise},
 url = {https://proceedings.neurips.cc/paper_files/paper/2024/file/a178bd942c97f51ec069ddceeb55591b-Paper-Conference.pdf},
 volume = {37},
 year = {2024}
}

@inproceedings{NEURIPS2019_3557a86d,
 author = {Diakonikolas, Ilias and Kane, Daniel and Manurangsi, Pasin},
 booktitle = {Advances in Neural Information Processing Systems},
 editor = {H. Wallach and H. Larochelle and A. Beygelzimer and F. d\textquotesingle Alch\'{e}-Buc and E. Fox and R. Garnett},
 pages = {},
 publisher = {Curran Associates, Inc.},
 title = {Nearly Tight Bounds for Robust Proper Learning of Halfspaces with a Margin},
 url = {https://proceedings.neurips.cc/paper_files/paper/2019/file/3557a86db669836730d946052d988e46-Paper.pdf},
 volume = {32},
 year = {2019}
}

@article{10.1007/BF01300374,
author = {Goldman, S. A. and Sloan, R. H.},
title = {Can PAC learning algorithms tolerate random attribute noise?},
year = {1995},
issue_date = {July      1995},
publisher = {Springer-Verlag},
address = {Berlin, Heidelberg},
volume = {14},
number = {1},
issn = {0178-4617},
url = {https://doi.org/10.1007/BF01300374},
doi = {10.1007/BF01300374},
journal = {Algorithmica},
month = jul,
pages = {70–84},
numpages = {15}
}

@article{o2021analysis,
  title={Analysis of boolean functions},
  author={O'Donnell, Ryan},
  journal={arXiv preprint arXiv:2105.10386},
  year={2021}
}

\newpage
\appendix


\section{Proof of Theorem~\ref{thm:erased}}
Throughout this appendix, $\bxi=(\mb,\zb,y)$ denotes a fresh erased example as in Section~\ref{sec3}. In particular, $\zb=\mb\odot\xb$, $\|\xb\|_2\leq1$, and the target satisfies
\begin{align}
    \|\wb^*\|_2=1,\qquad y=\sign(\langle\wb^*,\xb\rangle),\qquad y\langle\wb^*,\xb\rangle\geq\gamma.\label{assump:margin}
\end{align}
We take $\sign(0)=1$. 

\subsection{Construction of the convex polynomial loss}\label{app:A.1}
For a polynomial $P(t)=\sum_j p_jt^j$, write $\|P\|_{\mathrm{coef}}=\sum_j|p_j|$. Let $T_r$ be the Chebyshev polynomial of the first kind, defined by 
\begin{align*}
    T_0(v)=1,\qquad T_1(v)=v, \qquad T_{r+1}(v)=2vT_r(v)-T_{r-1}(v).
\end{align*}
The same recurrence for cosines gives
\begin{align*}
    T_r(\cos\theta)=\cos(r\theta).
\end{align*}
Set
\begin{align*}
    r=\left\lceil\frac4{\sqrt\gamma}\right\rceil,\qquad
    s=\left\lceil\log_2\frac{16}{\epsilon}\right\rceil,\qquad
    k=2s(r-1)+2.
\end{align*}
In particular, $r\geq4$, $s\geq5$, and $k\geq32$. Define
\begin{align}
    Q_r(u)&=\frac{1-T_r(1-2u)}{2r^2u},\qquad Q_r(0)=1,\notag\\
    R(u)&=Q_r(u)^{2s},\qquad B=\int_0^1uR(u)\,du,\qquad \ell(t)=\frac1B\int_t^1(u-t)R(u)\,du.\label{eq:erased-loss}
\end{align}
The following lemma establishes that these formulas define the required loss.

\begin{lemma}[Polynomial surrogate]\label{lm:polynomial-surrogate}
The function $\ell$ in \eqref{eq:erased-loss} is a polynomial of degree $k$, is convex and nonnegative on $[-1,1]$, and satisfies
\begin{align*}
    \ell(0)=1,\qquad \ell(t)\geq1\quad(-1\leq t\leq0),\qquad \ell(t)\leq\epsilon/16\quad(\gamma\leq t\leq1).
\end{align*}
Moreover, $\|\ell\|_{\mathrm{coef}}\leq64^k$ and $k=O(\gamma^{-1/2}\log(1/\epsilon))$. 
\end{lemma}
\begin{proof}[Proof of Lemma~\ref{lm:polynomial-surrogate}]
We first bound $Q_r$ in $[0,1]$. Since $T_r(1)=1$, its numerator is divisible by $u$, so $Q_r$ is a polynomial of degree $r-1$. For $u=\sin^2\theta$, where $0<\theta\leq\pi/2$, the identity $T_r(\cos(2\theta))=\cos(2r\theta)$ gives
\begin{align*}
     Q_r(u)=\bigg(\frac{\sin(r\theta)}{r\sin\theta}\bigg)^2
\end{align*}
Since $\sin(r\theta)/(r\sin\theta)\rightarrow1$ as $\theta\rightarrow0$, we have $Q_r(0)=1$. The sine addition formula implies, by induction, that $|\sin(r\theta)|\leq r\sin\theta$, and hence $Q_r(u)\leq1$. Also, $|\sin(r\theta)|\leq1$ gives $Q_r(u)\leq(r^2 u)^{-1}$. Consequently,
\begin{align*}
    0\leq Q_r(u)\leq\min\{1,(r^2u)^{-1}\},\qquad 0<u\leq1.
\end{align*}
By Markov's inequality for polynomials, every polynomial $p$ of degree at most $n$ satisfies
\begin{align*}
    \max_{u\in[0,1]}|p'(u)|\leq\max_{u\in[0,1]}2n^2|p(u)|.
\end{align*}
Since $Q_r$ has degree at most $r-1$ and is bounded by $1$ on $[0,1]$, we have
\begin{align*}
    \max_{u\in[0,1]}|Q_r'(u)|\leq 2(r-1)^2.
\end{align*}
Using $Q_r(0)=1$ and the mean value theorem,
\begin{align*}
    1-Q_r(u)\leq u\max_{v\in[0,1]}|Q_r'(v)|\leq2(r-1)^2u\leq 2r^2 u.
\end{align*}
Since $R$ is an even power of a polynomial, $R(u)\geq 0$ for every $u$. For $t\leq1$, differentiation gives
\begin{align*}
    \ell(t)\geq 0,\qquad\ell'(t)=-\frac{1}{B}\int_t^1 R(u)du\leq0,\qquad\ell''(t)=\frac{R(t)}{B}\geq 0.
\end{align*}
The definition of $B$ gives $\ell(0)=1$, so monotonicity proves $\ell(t)\geq1$ for $t\leq0$. The degree is $2s(r-1)+2=k$.

Next, we prove that $\ell(t)\leq\epsilon/16$ for $\gamma\leq t\leq1$. It suffices to prove $\ell(\gamma)\leq\epsilon/16$. We first show a lower bound for the normalization factor $B$ by measuring the mass near zero:
\begin{align}
    B&=\int_0^1 uQ_r(u)^{2s}du\notag\\
    &\geq\int_0^{1/(2r^2)}u(1-2r^2u)^{2s}du=\frac{1}{4r^4}\int_0^1v(1-v)^{2s}dv=\frac{1}{4r^4(2s+1)(2s+2)}.\label{ineq:B}
\end{align}
For the integral, we use $Q_r(u)\leq(r^2u)^{-1}$ to obtain
\begin{align*}
    \int_\gamma^1(u-\gamma)R(u)\,du\leq r^{-4s}\int_{\gamma}^{\infty}(u-\gamma)u^{-2s}du=\frac{r^{-4}(r^2\gamma)^{2-2s}}{(2s-1)(2s-2)}.
\end{align*}
Dividing by the lower bound for $B$, we obtain
\begin{align*}
    \ell(\gamma)\leq 4\frac{(2s+1)(2s+2)}{(2s-1)(2s-2)}(r^2\gamma)^{2-2s}\leq 20(r^2\gamma)^{2-2s},\qquad s\geq2.
\end{align*}
Since $r^2\gamma\geq16$ and our choice has $s\geq5$,
\begin{align*}
    \ell(\gamma)\leq20\cdot 16^{2-2s}\leq 2^{-s}\leq\epsilon/16.
\end{align*}

Now we prove the coefficient bound. Write $P_j(u)=T_j(1-2u)$. The Chebyshev recurrence becomes
\begin{align*}
    P_{j+1}(u)=2(1-2u)P_j(u)-P_{j-1}(u).
\end{align*}
Using the triangle inequality and submultiplicativity of coefficient norm, we get
\begin{align*}
    \|P_{j+1}\|_{\mathrm{coef}}\leq2\|1-2u\|_{\mathrm{coef}}\|P_j\|_{\mathrm{coef}}+\|P_{j-1}\|_{\mathrm{coef}}=6\|P_j\|_{\mathrm{coef}}+\|P_{j-1}\|_{\mathrm{coef}}.
\end{align*}
By induction on initial cases $\|P_0\|_{\mathrm{coef}}=1$, $\|P_1\|_{\mathrm{coef}}=3\leq 7$, we get $\|P_j\|_{\mathrm{coef}}\leq 7^j$. Write $P_r(u)=1+\sum_{j=1}^r a_j u^j$, where the constant term is one since $T_r(1)=1$. Consequently, since $r\geq 4$
\begin{align*}
    \|Q_r\|_{\mathrm{coef}}=\frac{1}{2r^2}\sum_{j=1}^{r}|a_j|\leq\frac{7^r-1}{2r^2}\leq\frac{7^r}{2r^2}\leq 7^{r-1}.
\end{align*}
Applying submultiplicativity repeatedly,
\begin{align}
    \|R\|_{\mathrm{coef}}\leq\|Q_r\|_{\mathrm{coef}}^{2s}\leq7^{2s(r-1)}\leq7^{k-2}.\label{ineq:R}
\end{align}
Note that integrating a polynomial from $t$ to 1 increases its coefficient norm by at most a factor of $2$. To see this, write $P(t)=\sum_j p_jt^j$ and take its integral with zero constant term: $A(t)=\sum_j\frac{p_j}{j+1}t^{j+1}$. Integration divides each coefficient by a positive integer, so $\|A\|_{\mathrm{coef}}\leq\|P\|_{\mathrm{coef}}$. Since $\int_t^1 P(u)du=A(1)-A(t)$,
\begin{align*}
    \bigg\|\int_t^1 P(u)du\bigg\|_{\mathrm{coef}}\leq|A(1)|+\|A\|_{\mathrm{coef}}\leq2\|P\|_{\mathrm{coef}}.
\end{align*}
Now observe that
\begin{align*}
    \ell(t) =\frac{1}{B}\int_t^1\bigg(\int_v^1R(u)\,du\bigg)dv.
\end{align*}
Applying the observation twice gives
\begin{align*}
    \|\ell\|_{\mathrm{coef}}\leq\frac{4}{B}\|R\|_{\mathrm{coef}}.
\end{align*}
Using \eqref{ineq:B} and \eqref{ineq:R}, we obtain
\begin{align*}
    \|\ell\|_{\mathrm{coef}}\leq 4\cdot(256s^2r^4)\cdot 7^{k-2}\leq 1024k^4 7^{k-2}\leq 64^k,\qquad k\geq 32.
\end{align*}
\end{proof}

\subsection{Unbiased loss and gradient estimates}\label{app:A.2}
For $\balpha\in\ZZ_{\geq0}^d$, write $|\balpha|=\sum_i\alpha_i$, $\balpha!=\prod_i\alpha_i!$, and $S_{\balpha}=\{i:\alpha_i>0\}$. The corrected monomial is
\begin{align}
    \hat{\xb^{\balpha}}(\bxi)=q^{-|S_{\balpha}|}\prod_{i\in S_{\balpha}}z_i^{\alpha_i},\qquad\bxi=(\mb,\zb,y),\qquad\zb=\mb\odot\xb.\label{eq:monomial-estimator}
\end{align}
Since $m_i^{\alpha_i}=m_i$ when $\alpha_i>0$, independence of the mask bits gives
\begin{align}
    \EE_{\mb}[\hat{\xb^{\balpha}}|\xb,y]=\xb^{\balpha}.\label{eq:monomial}
\end{align}
Thus each distinct coordinate contributes one factor of $q^{-1}$ regardless of its multiplicity in the monomial.

Write $\ell(t)=\sum_{j=0}^{k}c_jt^j$. Its value on a clean sample is
\begin{align*}
    \ell(y\langle\wb,\xb\rangle)=\sum_{j=0}^{k}c_j(y\langle\wb,\xb\rangle)^j.
\end{align*}
The multinomial theorem expands this quantity as
\begin{align*}
    (y\langle\wb,\xb\rangle)^j=y^j\sum_{|\balpha|=j}\frac{j!}{\balpha!}\wb^{\balpha}\xb^{\balpha}.
\end{align*}
Replacing each monomial by its estimator \eqref{eq:monomial-estimator} gives the estimator
\begin{align}
    \hat{\mu}_j(\wb;\bxi)=y^j\sum_{|\balpha|=j}\frac{j!}{\balpha!}\wb^{\balpha}\hat{\xb^{\balpha}}(\bxi).\label{eq:mu-estimator}
\end{align}
Define
\begin{align}
    \hat{\ell}(\wb;\bxi)=\sum_{j=0}^{k}c_j\hat{\mu}_j(\wb;\bxi),\qquad\hat{\gb}(\wb;\bxi)=\nabla_{\wb}\hat{\ell}(\wb;\bxi).\label{eq:gradient}
\end{align}
We use a single constant to bound the loss and gradient estimates,
\begin{align}
    G=k\sum_{j=0}^k|c_j|q^{-j}.\label{eq:G}
\end{align}
The coefficient bound in Lemma~\ref{lm:polynomial-surrogate} implies
\begin{align*}
    G\leq k(64/q)^k.
\end{align*}

\begin{lemma}[Unbiasedness and uniform bounds]\label{lm:unbiased}
For every fixed $\wb\in\mathbb{B}_d$ and clean pair $(\xb,y)$,
\begin{align}
    &\EE_{\mb}[\hat{\ell}(\wb;\bxi)|\xb,y]=\ell(y\langle\wb,\xb\rangle),\label{eq:erased-moment}\\
    &\EE_{\mb}[\hat{\gb}(\wb;\bxi)|\xb,y]=\nabla_{\wb}\ell(y\langle\wb,\xb\rangle).\label{eq:erased-estimators}
\end{align}
For every realization of the mask $\mb$,
\begin{align}
    |\hat{\ell}(\wb;\bxi)|\leq G/k,\qquad \|\hat{\gb}(\wb;\bxi)\|_2\leq G.\label{ineq:deterministic-bound}
\end{align}
Averaging over $(\xb,y)$ gives
\begin{align*}
    \EE_{\bxi}[\hat{\ell}(\wb;\bxi)]=L(\wb),\qquad \EE_{\bxi}[\hat{\gb}(\wb;\bxi)]=\nabla L(\wb).
\end{align*}
\end{lemma}
\begin{proof}[Proof of Lemma~\ref{lm:unbiased}.]
\eqref{eq:monomial} and \eqref{eq:mu-estimator} give
\begin{align*}
    \EE_{\mb}[\hat{\mu}_j(\wb;\bxi)|\xb,y]=y^j\sum_{|\balpha|=j}\frac{j!}{\balpha!}\wb^{\balpha}\xb^{\balpha}=(y\langle\wb,\xb\rangle)^j.
\end{align*}
Summing over $j$ proves \eqref{eq:erased-moment}. Differentiating this proves \eqref{eq:erased-estimators}. 

For the deterministic bounds, note that $\|\zb\|_2\leq1$ and $|\hat{\xb^{\balpha}}|\leq q^{-j}|\zb^{\balpha}|$ when $|\balpha|=j$. Consequently, \eqref{eq:mu-estimator}, triangle inequality and the multinomial theorem give
\begin{align*}
    |\hat{\mu}_j|\leq\sum_{|\balpha|=j}\frac{j!}{\balpha!}|\wb^{\balpha}\hat{\xb^{\balpha}}|\leq q^{-j}\sum_{|\balpha|=j}\frac{j!}{\balpha!}|\wb^{\balpha}\zb^{\balpha}|=q^{-j}\bigg(\sum_i|w_iz_i|\bigg)^j\leq q^{-j},
\end{align*}
and hence $|\hat{\ell}|\leq\sum_j|c_j|q^{-j}=G/k$.

Differentiating the multinomial expansion \eqref{eq:mu-estimator} gives
\begin{align*}
    \frac{\partial\hat{\mu}_j}{\partial w_i}=jy^j\sum_{|\balpha|=j-1}\frac{(j-1)!}{\balpha!}\wb^{\balpha}\hat{x_i\xb^{\alpha}}.
\end{align*}
Applying the same calculation gives
\begin{align*}
    \bigg|\frac{\partial\hat{\mu}_j}{\partial w_i}\bigg|&\leq j\sum_{|\balpha|=j-1}\frac{(j-1)!}{\balpha!}|\wb^{\balpha}\hat{x_i\xb^{\balpha}}|\\
    &\leq jq^{-j}\sum_{|\balpha|=j-1}\frac{(j-1)!}{\balpha!}|\wb^{\balpha}z_i\zb^{\balpha}|=jq^{-j}|z_i|\bigg(\sum_l|w_lz_l|\bigg)^{j-1}\leq jq^{-j}|z_i|.
\end{align*}
Therefore,
\begin{align*}
    &|\hat{g}_i|\leq|z_i|\sum_{j=1}^{k}j|c_j|q^{-j}\leq G|z_i|,\\
    &\|\hat{\gb}\|_2^2\leq G^2\|\zb\|_2^2\leq G^2.
\end{align*}
This proves \eqref{ineq:deterministic-bound}.
\end{proof}

\paragraph{Evaluation by a coordinate recurrence.}
Let $M_{i,j}$ be the estimator in \eqref{eq:mu-estimator} restricted to the first $i$ coordinates. Initialize $M_{0,0}=1$ and $M_{0,j}=0$ for $1\leq j\leq k$. Grouping terms by the exponent $h$ of the $i$-th coordinate gives
\begin{align}\label{eq:app-erased-recurrence}
    M_{i,j} =M_{i-1,j}+\frac1q\sum_{h=1}^j\binom jh(yw_iz_i)^h M_{i-1,j-h}.
\end{align}
The first term omits coordinate $i$. Every term with $h>0$ uses it and therefore carries exactly one additional factor $q^{-1}$. At $i=d$ we recover 
\begin{align}\label{eq:app-erased-evaluation-output}
    \hat{\mu}_j=M_{d,j},\qquad\hat{\ell}=\sum_{j=0}^k c_jM_{d,j},\qquad\hat{\gb}=\sum_{j=0}^k c_j\nabla_{\wb}M_{d,j}.
\end{align}
Precomputing the powers $(yw_iz_i)^h$ and binomial coefficients takes $O(dk + k^2)$ operations. Each of the $O(dk)$ entries costs $O(k)$ operations. By differentiating the recurrence using the product rule, each partial derivative can likewise be computed in $O(k)$ operations. Maintaining all $d$ partial derivatives per entry therefore takes $O(d^2k^2)$ operations in total.

\subsection{Algorithm}\label{app:A.3}
Each iteration consumes one independent sample, so the number of updates $T$ equals the sample size $N$. Choose the loss by \eqref{eq:erased-loss} and $G$ by \eqref{eq:G}. Set
\begin{align}
    N=\bigg\lceil\frac{256G^2}{\epsilon^2}\log\frac{1}{\delta}\bigg\rceil,\qquad\eta=\frac{1}{G\sqrt{N}}.\label{eq:choice}
\end{align}
Algorithm~\ref{alg:erased-labeled} performs projected SGD and returns the average of its iterates. Here $\Pi_{\mathbb{B}_d}(\vb)=\vb/\max\{1,\|\vb\|_2\}$.

\begin{algorithm2e}[htbp]
\caption{Learning a margin halfspace from erased labeled samples}
\label{alg:erased-labeled}
\SetAlgoNoLine
\SetAlgoLongEnd
\DontPrintSemicolon
\LinesNumbered
\KwIn{$q,\gamma\in(0,1]$, $\epsilon,\delta\in(0,1/2]$ and a stream of independent erased labeled examples $\bxi_t$.}
$\wb_1\gets\zero$, $\vb\gets\zero$\;
\For{$t=1,\ldots,N$}{
    Read a fresh erased labeled example $\bxi_t$\;
    $\hat{\gb}_t\gets\hat{\gb}(\wb_t;\bxi_t)$ using \eqref{eq:gradient}\;
    $\vb\gets\vb+\wb_t$\;
    $\wb_{t+1}\gets\Pi_{\mathbb{B}_d}(\wb_t-\eta\hat{\gb}_t)$\;
}
\KwRet{$\hat{\wb}=\vb/T$.}
\end{algorithm2e}

\subsection{Optimization bound}\label{app:A.4}
We first derive the optimization bound, following the projected stochastic gradient  framework of \cite{nemirovski2009robust}. Let $\cF_t=\sigma(\mb_s,\zb_s,y_s:1\leq s\leq t)$ be the sigma-field generated by the first $t$ training examples, with $\cF_0$ trivial, and write $\EE_{t-1}$ for conditional expectation given $\cF_{t-1}$. Then $\wb_t$ is $\cF_{t-1}$-measurable, and the observation $\bxi_t=(\mb_t,\zb_t,y_t)$ is independent of $\cF_{t-1}$. Lemma~\ref{lm:unbiased} gives
\begin{align}
    \bar{\gb}_t:=\EE_{t-1}[\hat{\gb}_t]=\nabla L(\wb_t),\qquad \|\hat{\gb}_t\|_2\leq G.\label{ineq:norm-bound}
\end{align}
Define
\begin{align*}
    D_t=\langle\bar{\gb}_t-\hat{\gb}_t,\wb_t-\wb^*\rangle.
\end{align*}
Then $\EE_{t-1}D_t=0$, so $(D_t)_{t=1}^T$ is a martingale difference sequence with respect to $(\cF_t)_{t=0}^T$.

\begin{lemma}[Averaged iterates]\label{lm:erased-opt}
The output of Algorithm~\ref{alg:erased-labeled} satisfies
\begin{align*}
    L(\hat{\wb})-L(\wb^*)\leq\frac{1}{2\eta T}+\frac{\eta}{2T}\sum_{t=1}^T\|\hat{\gb}_t\|_2^2+\frac{1}{T}\sum_{t=1}^{T}D_t.
\end{align*}
In particular, with step size $\eta=1/(G\sqrt{T})$,
\begin{align*}
    \EE[L(\hat{\wb})]\leq L(\wb^*)+\frac{G}{\sqrt T}\leq\frac{\epsilon}{16}+\frac{G}{\sqrt T}.
\end{align*}
\end{lemma}
\begin{proof}[Proof of Lemma~\ref{lm:erased-opt}.]
Projection onto the unit ball satisfies $\|\Pi_{\mathbb B_d}(\vb)-\ub\|_2\leq\|\vb-\ub\|_2$ for $\ub\in\mathbb B_d$. Applying this inequality to each update gives
\begin{align}
    2\eta\langle\hat{\gb}_t,\wb_t-\wb^*\rangle\leq\|\wb_t-\wb^*\|_2^2-\|\wb_{t+1}-\wb^*\|_2^2+\eta^2\|\hat{\gb}_t\|_2^2
\end{align}
Convexity and \eqref{ineq:norm-bound} imply
\begin{align*}
    L(\wb_t)-L(\wb^*)\leq\langle\bar{\gb}_t,\wb_t-\wb^*\rangle=\langle\hat{\gb}_t,\wb_t-\wb^*\rangle+D_t.
\end{align*}
Summing over $t$ telescopes the squared distances.  Since $\|\wb_1-\wb^*\|_2=1$, dropping the final nonnegative squared distance gives
\begin{align*}
    \frac{1}{T}\sum_{t=1}^{T}L(\wb_t)-L(\wb^*)\leq\frac{1}{2\eta T}+\frac{\eta}{2T}\sum_{t=1}^{T}\|\hat{\gb}_t\|_2^2+\frac{1}{T}\sum_{t=1}^{T}D_t.
\end{align*}
Convexity gives $L(\hat{\wb})\leq T^{-1}\sum_t L(\wb_t)$. Taking expectations, using $\EE D_t=0$ and \eqref{ineq:norm-bound} imply
\begin{align*}
    \EE[L(\hat{\wb})]-L(\wb^*)\leq\frac{1}{2\eta T}+\frac{\eta G^2}{2}=\frac{G}{\sqrt{T}}.
\end{align*}
Together with $L(\wb^*)\leq\epsilon/16$, this proves the lemma.
\end{proof}

\subsection{High-probability guarantee}\label{app:A.5}
\begin{lemma}[Concentration]\label{lm:erased-loss-concentration}
With probability at least $1-\delta$,
\begin{align*}
    L(\hat{\wb})-L(\wb^*)\leq 8G\sqrt{\frac{\log(1/\delta)}{T}}.
\end{align*}
\end{lemma}
\begin{proof}[Proof of Lemma~\ref{lm:erased-loss-concentration}.]
We control the two sums in Lemma~\ref{lm:erased-opt}. The uniform gradient bound and the prescribed step size give
\begin{align*}
    \frac{1}{2\eta T}+\frac{\eta}{2T}\sum_{t=1}^T\|\hat{\gb}_t\|_2^2\leq\frac{1}{2\eta T}+\frac{\eta G^2}{2}=\frac{G}{\sqrt{T}}.
\end{align*}
For the martingale differences, both $\wb_t$ and $\wb^*$ lies in $\mathbb{B}_d$, and therefore
\begin{align*}
    |D_t|\leq(\|\bar{\gb}_t\|_2+\|\hat{\gb}_t\|_2)\|\wb_t-\wb^*\|_2\leq 4G.
\end{align*}
The Azuma--Hoeffding inequality yields
\begin{align*}
    \Pr\Bigg[\frac{1}{T}\sum_{t=1}^{T}D_t>4G\sqrt{\frac{2\log(1/\delta)}{T}}\Bigg]\leq\delta.
\end{align*}
Substituting these bounds into Lemma~\ref{lm:erased-opt} gives
\begin{align*}
    L(\hat{\wb})-L(\wb^*)\leq \frac{G}{\sqrt{T}}+4G\sqrt{\frac{2\log(1/\delta)}{T}}\leq8G\sqrt{\frac{\log(1/\delta)}{T}}.
\end{align*}
\end{proof}

Now we are ready to prove the learning guarantee in Theorem~\ref{thm:erased}.
\begin{proof}[Proof of Theorem~\ref{thm:erased}.]
The choice \eqref{eq:choice} and Lemma~\ref{lm:erased-loss-concentration} imply, with probability at least $1-\delta$,
\begin{align*}
    L(\hat{\wb})\leq L(\wb^*)+8G\sqrt{\frac{\log(1/\delta)}{T}}\leq\frac{\epsilon}{16}+\frac{\epsilon}{2}<\epsilon.
\end{align*}
By Lemma~\ref{lm:polynomial-surrogate}, $\operatorname{err}_{\cD}(\hat{\wb})\leq L(\hat{\wb})\leq\epsilon$. The algorithm uses
\begin{align*}
    N=T=O\bigg(\frac{G^2}{\epsilon^2}\log\frac{1}{\delta}\bigg)=O\Bigg(\frac{k^2}{\epsilon^2}\bigg(\frac{64}{q}\bigg)^{2k}\log\frac{1}{\delta}\Bigg)\leq\bigg(\frac{C}{q}\bigg)^{O(\gamma^{-1/2}\log(1/\epsilon))}\log\frac{1}{\delta}.
\end{align*}
Constructing the loss takes $O(k^2)$ operations. Each stochastic gradient takes $O(d^2k^2)$ operations by \eqref{eq:app-erased-recurrence}, \eqref{eq:app-erased-evaluation-output}, and projection and accumulation take $O(d)$ operations. The total is $O(k^2+d^2k^2T)=O(d^2k^2N)$. Finally, $k\leq N$, so the total runtime is $d^2\cdot\operatorname{poly}(N,\log(1/\delta))$.
\end{proof}

\newpage
\section{Proof of Theorem~\ref{thm:lower-bound}}\label{app:B}

For a clean law $\cP$ on $\RR^d\times\{\pm1\}$, let $\cQ(\cP)$ denote the law of $(\mb,\mb\odot\xb,y)$, where $(\xb,y)\sim\cP$ and $\mb$ has independent $\operatorname{Bernoulli}(q)$ entries, independent of $(\xb,y)$. Each example has a fresh mask. We use $\operatorname{TV}(\cP,\cQ)=\sup_{A}|\cP(A)-\cQ(A)|$ and the clean error in \ref{ineq:conflict}.

\begin{theorem}[Theorem~\ref{thm:lower-bound}, restated]
For fixed $q\in(0,1)$, there are constants $c_q,C_q,\gamma_q>0$ such that, for every $\gamma\in(0,\gamma_q]$, $\epsilon\in(0,1/16]$, and $\delta\in(0,1/3]$, the following holds in every dimension $d\geq C_q\gamma^{-1/2}$: Suppose that, for every distribution $\cP$ satisfying \eqref{assump:margin}, an algorithm uses at most $N$ independent observations from $\cQ(\cP)$ and returns a classifier $f$ satisfying $\operatorname{err}_{\cP}(f)\leq\epsilon$ with probability at least $1-\delta$. Then,
\begin{align*}
    N\geq\frac{c_q}{\epsilon}\exp\bigg(\frac{c_q}{\sqrt{\gamma}}\bigg)\log\frac{1}{\delta}.
\end{align*}
\end{theorem}

We first construct two problems that force opposite predictions on a common input component. We bound the total variation distance between their erased laws by reducing each mask to a one-dimensional Gaussian channel. Only the final testing argument depends on $\epsilon$ and $\delta$.

\subsection{A signed measure with vanishing moments}
The following interpolation construction uses quadratically spaced nodes, as in the dual-polynomial constructions of \cite{spalek2008dual, v012a016}. We prove all estimates needed here.

\begin{lemma}[Cancellation weights]\label{lm:cancellation-weights}
For every integer $K\geq1$, there are weights $(c_h)_{h\in\cH_K}$ on $\cH_K=\{0,1\}\cup\{4i^2:1\leq i\leq K\}$ satisfying
\begin{align}
    c_0=1,\qquad\sum_{h\in\cH_K}c_h p(h)=0\qquad\forall p:\deg p\leq K,\qquad 2\leq L:=\sum_{h\in\cH_K}|c_h|<4.\label{eq:cancellation}
\end{align}
In particular, for $c_h^{+}=\max\{c_h,0\}$ and $c_h^-=\max\{-c_h,0\}$, $\sum_h c_h^+=\sum_h c_h^-=L/2$.
\end{lemma}
\begin{proof}[Proof of Lemma~\ref{lm:cancellation-weights}.]
Define
\begin{align*}
    A(t)=\prod_{h\in\cH_K}(t-h),\qquad c_h=\frac{A'(0)}{A'(h)}.
\end{align*}
Lagrange interpolation gives
\begin{align*}
    p(t)=\sum_{h\in\cH_K}p(h)\frac{A(t)}{(t-h)A'(h)}\qquad(\deg p\leq K+1).
\end{align*}
For $\deg p\leq K$, comparison of the coefficients of $t^{K+1}$ gives $\sum_hp(h)/A'(h)=0$. Multiplication by $A'(0)$ proves the cancellation in \eqref{eq:cancellation}. 

Notice that
\begin{align*}
    A'(h)=\prod_{\substack{u\in\cH_K\\u\neq h}}(h-u).
\end{align*}
For $1\leq i\leq K$, factoring differences of squares then gives
\begin{align*}
    |c_{4i^2}|&=\frac{|A'(0)|}{|A'(4i^2)|}=\frac{4^K(K!)^2}{4^Ki^2(4i^2-1)\prod_{1\leq j\leq K,j\neq i}|i^2-j^2|}\\
    &=\frac{(K!)^2}{i^2(4i^2-1)\prod_{1\leq j\leq K,j\neq i}|i-j|\prod_{1\leq j\leq K,j\neq i}(i+j)}\\
    &=\frac{(K!)^2}{i^2(4i^2-1)(i-1)!(K-i)!\frac{(K+i)!}{2i\cdot i!}}\\
    &=\frac{2}{4i^2-1}\frac{(K!)^2}{(K-i)!(K+i)!}\leq\frac{2}{4i^2-1}.
\end{align*}
Consequently,
\begin{align*}
    S_K:=\sum_{i=1}^K|c_{4i^2}|\leq\sum_{i=1}^K\frac{2}{4i^2-1}=\sum_{i=1}^K\bigg(\frac1{2i-1}-\frac1{2i+1}\bigg)=1-\frac1{2K+1}<1.
\end{align*}
Cancellation for the constant polynomial gives $|c_1|=|1+\sum_i c_{4i^2}|\leq1+S_K$. Hence $L=1+|c_1|+S_K\leq2+2S_K<4$. The same cancellation makes the total positive and negative masses equal. Since the positive mass includes $c_0=1$, both masses are at least one, proving $L\geq2$.
\end{proof}

Thus the probability measures $\mu_+=(2/L)\sum_hc_h^+\delta_h$ and $\mu_-=(2/L)\sum_hc_h^-\delta_h$ match all moments through degree $K$, with $\mu_{+}(0)=2/L>1/2$ and $\mu_{-}(0)=0$. On the equally spaced nodes $\cH_K=\{0,\cdots,K+1\}$, the same formula gives $c_h=(-1)^h{K+1\choose h}$, leaving only $2^{-K}$ mass at zero after normalization \citep{pmlr-v49-diakonikolas16a}. For related dual polynomial constructions, see \cite{spalek2008dual, bun2015dual, v012a016, sherstov2018power,bun2018polynomial,sherstov2019near}.

\subsection{Two margin-realizable distributions}
Fix an integer $K$ and a margin $\gamma>0$ satisfying
\begin{align}
    1\leq K\leq 1/(16\sqrt{\gamma}).\label{cond}
\end{align}
Work in dimension $d_0=n+1$, where
\begin{align}\label{eq:parameters}
    n=2K,\qquad\ab=\frac{(1,\ldots,1)}{\sqrt n},\qquad\tau=\frac{1}{16\sqrt n}.
\end{align}
In world $i\in\{0,1\}$, draw a fair label $Y$ and then a nonnegative height index $H\in\mathcal H_K$ with the indicated conditional law:
\begin{align}\label{eq:mixtures}
\begin{array}{c|cc}
 & H\mid Y=+1 & H\mid Y=-1\\ \hline
 i=0 & \mu_+ & \mu_-\\
 i=1 & \mu_- & \mu_+
\end{array}
\end{align}
Independently of $(H,Y)$, draw independent random variables
\begin{align*}
    U\sim\operatorname{Unif}[-\gamma/4,\gamma/4],\qquad
    \bW\sim N(\zero,\tau^2(I_n-\ab\ab^\top)),
\end{align*}
and set
\begin{align*}
    S=4\gamma YH+U,\qquad \bV=S\ab+\bW,\qquad \bX=(1/2,\bV)\in\RR^{d_0}.
\end{align*}
Write $\tilde{\cP}_i$ for the resulting law of $(\bX,Y)$. Define the actual, bounded laws by
\begin{align*}
    \cP_i=\tilde{\cP}_i(\,\cdot\mid \cE),\qquad\cE=\{\|\bW\|_2\leq1/2\}.
\end{align*}
The event $\cE$ is independent of $H,Y,U$. 

\begin{lemma}[Geometry of the bands]\label{lm:geometry}
$\cP_0,\cP_1$ are supported on $\cB_{d_0}$ and satisfy \eqref{assumption} with unit separator
\begin{align}
    \wb_0=(4\gamma,b_\gamma\ab),\qquad \wb_1=(-4\gamma,b_\gamma\ab),\qquad
    b_\gamma=\sqrt{1-16\gamma^2}.\label{eq:weights}
\end{align}
The event $H = 0$ has probability $1/L > 1/4$ in both problems. Conditional on this event, the input laws coincide and the labels are opposite. For each label, the two input laws have identical moments through degree $K$, both before and after conditioning on $\cE$.

\end{lemma}
\begin{proof}[Proof of Lemma~\ref{lm:geometry}.]
All bands satisfy
\begin{align*}
    |S|\leq B:=16\gamma K^2+\gamma/4\leq32\gamma K^2\leq1/8<1/4.
\end{align*}
Since $\bW\perp\ab$, conditioning on $\cE$ gives
\begin{align*}
    \|\bX\|_2^2=1/4+S^2+\|\bW\|_2^2\leq1/4+1/16+1/4=9/16<1.
\end{align*}
Both vectors in \eqref{eq:weights} have norm one, and $4/5\leq b_{\gamma}\leq 1$ for $\gamma\leq 1/8$. The central band corresponds to $H=0$, which has label $+1$ in world zero and $-1$ in world one.  There $|S|\leq\gamma/4$, so in either case the signed score is at least $2\gamma-b_\gamma\gamma/4\geq7\gamma/4$. On every other band, $H\geq1$, so $|S|\geq4\gamma-\gamma/4=15\gamma/4$ and $Y=\sign(S)$. For either value of the bias,
\begin{align*}
    Y\langle \wb_i,\bX\rangle\geq-2\gamma+b_\gamma|S|\geq-2\gamma+\frac{4}{5}\cdot\frac{15\gamma}{4}=\gamma.
\end{align*}
Since $\mu_+(\{0\})=2/L$ and $\mu_-(\{0\})=0$, each world puts mass $1/L$ on $H=0$, with opposite labels. 
For fixed $Y,U,\bW$, any polynomial in $\bX$ of degree at most $K$ is a polynomial in $H$ of degree at most $K$. Its expectation over $H$ is the same under $\mu_{+}$ and $\mu_{-}$. Averaging over $U,\bW$ proves the claim with or without conditioning on $\cE$.
\end{proof}

For $d>d_0$, pad inputs and separators with zeros. The additional observed coordinates are zero and their mask bits are independent of the original observations, so this preserves the margins and all total variation distances below.

\subsection{The initial difference between the scalar laws}\label{app:B.3}
We first work under the unconditional law $\tilde{\cP}_i$ and fix a label $y\in\{\pm1\}$. The Gaussian channel in the next subsection acts on $S/\tau$. To analyze it using Hermite polynomials, we express the conditional laws of $S/\tau$ relative to the standard Gaussian measure $\varphi$ on $\RR$.

Let $p_{i,y}$ be the Lebesgue density of $S$ given $Y=y$ in problem $i$. Write $\phi_\sigma$ for the Lebesgue density of $\cN(0,\sigma^2)$, so $d\varphi(x)=\phi_1(x)dx$. For any Borel set $A\subseteq\RR$, the substitution $s=\tau x$ gives
\begin{align*}
    \Pr_{\tilde{\cP}_i}(S/\tau\in A\mid Y=y)=\int_{\tau A}p_{i,y}(s)ds=\int_{A}\tau p_{i,y}(\tau x)dx=\int_{A}\frac{\tau p_{i,y}(\tau x)}{\phi_1(x)}d\varphi(x).
\end{align*}
The second integral shows that $S/\tau$ has Lebesgue density $\tau p_{i,y}(\tau x)$. The last integral gives its density $g_{i,y}$ with respect to $\varphi$. To express $g_{i,y}$ on the original scale, observe that
\begin{align}
    \phi_{\tau}(\tau x)=\frac{1}{\tau\sqrt{2\pi}}e^{-(\tau x)^2/(2\tau^2)}=\frac{\phi_1(x)}{\tau},\qquad g_{i,y}(x)=\frac{\tau p_{i,y}(\tau x)}{\phi_1(x)}=\frac{p_{i,y}(\tau x)}{\phi_{\tau}(\tau x)}\label{eq:g}
\end{align}
Subtracting the two conditional densities relative to $\varphi$ gives
\begin{align*}
    f_y(x):=g_{0,y}(x)-g_{1,y}(x)=\frac{p_{0,y}(\tau x)-p_{1,y}(\tau x)}{\phi_{\tau}(\tau x)}.
\end{align*}

The advantage of this representation is that integrating a polynomial against $f_y d\varphi$ compares its expectations under the two conditional laws. Moment matching therefore translates directly into vanishing low-degree Hermite coefficients. Below, function norms are taken with respect to $\varphi$.

\begin{lemma}[Density difference]\label{lm:difference}
For each $y\in\{\pm1\}$, $f_y$ is orthogonal in $L^2(\varphi)$ to all polynomials of degree at most $K$. Moreover, with $B=16\gamma K^2+\gamma/4$,
\begin{align*}
    \|f_y\|_2^2\leq\frac{1}{\gamma\sqrt{n}}\exp\bigg(\frac{B^2}{2\tau^2}\bigg).
\end{align*}
\end{lemma}
\begin{proof}[Proof of Lemma~\ref{lm:difference}.]
For every polynomial $p$ of degree at most $K$, the definition of $g_{i,y}$ gives
\begin{align*}
    \int p(x)f_y(x)d\varphi(x)=\EE_{\tilde{\cP}_0}[p(S/\tau)\mid Y=y]-\EE_{\tilde{\cP}_1}[p(S/\tau)\mid Y=y]=0.
\end{align*}
In fact, $S=\langle\ab,\bV\rangle$, so $p(S/\tau)$ is a polynomial of $\bV$ of degree at most $K$. Its conditional expectations agree by Lemma~\ref{lm:geometry}.

To bound the norm, write $\Delta_y=p_{0,y}-p_{1,y}$. Under $s=\tau\xb$, we have $d\varphi(x)=\phi_\tau(s)ds$. Hence one factor of the Gaussian density cancels in the integral of $f_y^2$:
\begin{align*}
    \|f_y\|_2^2=\int_{\RR}\bigg(\frac{\Delta_y(s)}{\phi_{\tau}(s)}\bigg)^2\phi_\tau(s)ds=\int_{-B}^{B}\frac{\Delta_y(s)^2}{\phi_{\tau}(s)}ds.
\end{align*}
Here $|S|\leq B$ under both laws. Since $S=4\gamma yH+U$ given $Y=y$, each $p_{i,y}$ is a mixture of uniform densities on intervals of length $\gamma/2$. Thus $0\leq p_{i,y}\leq 2/\gamma$, so $|\Delta_y|\leq2/\gamma$. Also
\begin{align*}
    \int|\Delta_y(s)|ds\leq\int(p_{0,y}+p_{1,y})(s)ds=2.
\end{align*}
Using $\phi_\tau(s)\geq\phi_\tau(B)$ on $[-B,B]$, we obtain
\begin{align*}
    \|f_y\|_2^2\leq\frac{2}{\gamma\phi_\tau(B)}\int|\Delta_y(s)|ds\leq\frac{4\sqrt{2\pi}\tau}{\gamma}\exp\bigg(\frac{B^2}{2\tau^2}\bigg).
\end{align*}
The claim follows from $\tau=1/(16\sqrt{n})$.
\end{proof}

\subsection{The Gaussian channel induced by a mask}
Let $A\subseteq[n]$ be the random set of retained coordinates of $\bV$ and let $r_A=\|\ab_A\|_2^2=|A|/n$. The first coordinate of $\bX$ is constant, so its mask bit and observed value are independent of the rest and have the same law in both problems. For $0\leq\rho\leq1$, define the Ornstein–Uhlenbeck operator
\begin{align*}
    (T_\rho f)(x)=\EE_{G}f\big(\rho x+\sqrt{1-\rho^2}G\big),\qquad G\sim\cN(0,1).
\end{align*}

\begin{lemma}[Contraction under erasure]\label{lm:contraction-under-erasure}
Conditional on $A$ and $Y=y$, the TV distance between the two laws of $\bV_A$ is $\frac{1}{2}\|T_{\sqrt{r_A}}f_y\|_1$. Moreover, with $\beta_q=\log(2/(1+q))>0$,
\begin{align*}
    \|T_{\sqrt{r_A}}f_y\|_2^2\leq r_A^{K+1}\|f_y\|_2^2,\qquad\EE_A[r_A^{K+1}]\leq e^{-\beta_q K}.
\end{align*}
\end{lemma}
\begin{proof}[Proof of Lemma~\ref{lm:contraction-under-erasure}.]
We work under the unconditioned laws $\tilde{\cP}_i$. First suppose that $A\neq\varnothing$ and set $\rho=\sqrt{r_A}$. Recall that
\begin{align*}
    \bV_A=S\ab_A+\bW_A,\qquad\bW_A\sim\cN\big(\zero,\tau^2(\Ib_{|A|}-\ab_A\ab_A^\top)\big).
\end{align*}
Since the signal lies entirely in the direction of $\ab_A$, we choose an orthonormal basis $\ub_1,\cdots,\ub_{|A|}$ of $\RR^{|A|}$ with $\ub_1=\ab_A/\sqrt{r_A}$. In this basis, the signal has first coordinate $\sqrt{r_A}S$ and vanishes in all remaining coordinates. Moreover, since
\begin{align*}
    \operatorname{Cov}(\bW_A)=\tau^2\big(\Ib_{|A|}-r_A\ub_1\ub_1^\top\big),
\end{align*}
the noise has variance $\tau^2(1-r_A)$ along $\ub_1$ and variance $\tau^2$ along every orthogonal direction. The Gaussian coordinates are independent because their covariance matrix is diagonal. Hence
\begin{align*}
    (\langle\ub_j,\bV_A\rangle)_{j=1}^{|A|}\overset{d}{=}\big(\sqrt{r_A}S+\tau\sqrt{1-r_A}G_1,\tau G_2,\cdots,\tau G_{|A|}\big),
\end{align*}
where the $G_j$'s are independent standard Gaussians, independent of $S$. 

The remaining $|A|-1$ coordinates are independent of the first and have identical distributions under both problems. They therefore contribute nothing to the total variation distance. It suffices to analyze the normalized first coordinate
\begin{align*}
    Z_A:=\frac{\langle\ab_A,\bV_A\rangle}{\tau\sqrt{r_A}}\overset{d}{=}\sqrt{r_A}\frac{S}{\tau}+\sqrt{1-r_A}G,
\end{align*}
where $G\sim\cN(0,1)$ is independent of $(S,Y)$. Thus, retaining a fraction $r_A$ of the coordinates amounts to passing the normalized signal $Z:=S/\tau$ through a one-dimensional Gaussian channel with correlation parameter $\sqrt{r_A}$.

Now fix a label $y$. Recall from \eqref{eq:g} that, conditional on $Y=y$, the density of $Z$ relative to $\varphi$ under problem $i$ is $g_{i,y}$. We claim that the corresponding density of $Z_A$ is $T_{\rho} g_{i,y}$.

To establish this claim, let $\psi$ be an arbitrary bounded measurable function. Conditioning on $Z$ and using the definition of $T_{\rho}$, we obtain
\begin{align*}
    \EE_i[\psi(Z_A)|A,Y=y]&=\EE_i\Big[\EE_G\big[\psi(\rho Z+\sqrt{1-\rho^2}G)\big]\Big| Y=y\Big]\\
    &=\EE_i[(T_\rho\psi)(Z)|Y=y]\\
    &=\int g_{i,y}(x)(T_\rho\psi)(x)d\varphi(x),
\end{align*}
where we used the independence of the mask and $(Z,Y)$. Now it suffices to prove the self-adjointness of $T_\rho$ with respect to the standard Gaussian measure which gives
\begin{align*}
    \int g_{i,y}(x)(T_\rho\psi)(x)d\varphi(x)=\int\psi(x)(T_\rho g_{i,y})(x)d\varphi(x).
\end{align*}
For any density $g$ relative to $\varphi$, expanding the definition of $T_{\rho}$ gives
\begin{align*}
    \int g(x)(T_\rho\psi)(x)d\varphi(x)&=\int g(x)\EE_G\Big[\psi(\rho x+\sqrt{1-\rho^2}G)\Big]d\varphi(x)\\
    &=\EE\Big[g(X_0)\psi(\rho X_0+\sqrt{1-\rho^2}G)\Big],
\end{align*}
where the second equality expresses integration against $\varphi$ as expectation over a standard Gaussian $X_0$, independent of $G$.

Writing $Z_0=\rho X_0+\sqrt{1-\rho^2}G$, observe that $(X_0,Z_0)$ is a centered jointly Gaussian pair with covariance matrix $\begin{bmatrix}
    1&\rho\\
    \rho&1
\end{bmatrix}$. Its distribution is invariant under exchanging the two coordinates. Consequently,
\begin{align*}
    \int g(x) T_\rho\psi(x) d\varphi(x)&=\EE[g(X_0)\psi(Z_0)]=\EE[g(Z_0)\psi(X_0)]\\
    &=\EE\big[\psi(X_0)\EE[g(Z_0)|X_0]\big]=\EE[\psi(X_0)(T_\rho g)(X_0)]=\int \psi(x) T_\rho g(x) d\varphi(x).
\end{align*}
Applying this identity with $g=g_{i,y}$, we conclude that
\begin{align*}
    \EE_i[\psi(Z_A)|A,Y=y]=\int \psi(x) (T_\rho g_{i,y})(x) d\varphi(x).
\end{align*}
Since this holds for every bounded measurable $\psi$, the conditional density of $Z_A$ relative to $\varphi$ is $T_\rho g_{i,y}$.

By linearity of $T_\rho$, the difference between the two output densities is therefore
\begin{align*}
    T_\rho g_{0,y}-T_\rho g_{1,y}=T_\rho(g_{0,y}-g_{1,y})=T_\rho f_y.
\end{align*}
Hence
\begin{align*}
    \operatorname{TV}\big(\cL_0(\bV_A|A,Y=y),\cL_1(\bV_A|A,Y=y)\big)&=\operatorname{TV}\big(\cL_0(Z_A|A,Y=y),\cL_1(Z_A|A,Y=y)\big)\\
    &=\frac{1}{2}\int\big|T_{\sqrt{r_A}}f_y(x)\big|d\varphi(x)=\frac{1}{2}\|T_{\sqrt{r_A}}f_y\|_1.
\end{align*}
When $A=\emptyset$, no coordinate of $\bV$ is observed, so the conditional observation laws coincide. The same identity remains valid since
\begin{align*}
    T_0 f_y=\int f_y d\varphi=\int g_{0,y}d\varphi-\int g_{1,y}d\varphi=0.
\end{align*}

Now we show the contraction of the high-degree Hermite coefficients. Let $(h_j)_{j\geq 0}$ denote the orthonormal Hermite basis of $L^2(\varphi)$. A standard property of the Ornstein–Uhlenbeck operator is that it acts diagonally on the Hermite basis \citep[\text{Proposition 11.37}]{o2021analysis}. Specifically, for any $f\in L^2(\varphi)$,
\begin{align*}
    T_\rho f=\sum_{j\geq0}\rho^j\hat{f}(j)h_j,\qquad\hat{f}(j)=\langle f,h_j\rangle_{L^2(\varphi)}.
\end{align*}
By Lemma~\ref{lm:difference}, $f_y$ is orthogonal to every polynomial of degree at most $K$. Since $h_j$ has degree $j$, we have $\hat{f}_y(j)=0$ for all $j\leq K$. Consequently, taking $\rho=\sqrt{r_A}$ and applying Parseval's identity gives
\begin{align*}
    \|T_{\sqrt{r_A}}f_y\|_2^2=\sum_{j>K}r_A^j|\hat{f}_y(j)|^2\leq r_A^{K+1}\sum_{j>K}|\hat{f}_y(j)|^2=r_A^{K+1}\|f_y\|_2^2.
\end{align*}

It remains to show that the contraction factor $r_A^{K+1}$ is exponentially small in expectation. Although masks retaining nearly all coordinates provide little contraction, such masks occur with exponentially small probability.

Let $D=n-|A|$ denote the number of erased coordinates. Since each coordinate is independently retained with probability $q$,
\begin{align*}
    D\sim\operatorname{Binomial}(n,1-q),\qquad r_A=1-\frac{D}{n}.
\end{align*}
Using $1-x\leq e^{-x}$ and $n=2K$, we have
\begin{align*}
    r_A^{K+1}\leq r_A^{K}=\bigg(1-\frac{D}{n}\bigg)^K\leq e^{-KD/n}=e^{-D/2}.
\end{align*}
Taking expectations and using independence of the erasures gives
\begin{align*}
    \EE_A[r_A^{K+1}]\leq\EE[e^{-D/2}]=(q+(1-q)e^{-1/2})^{2K}.
\end{align*}
By convexity of the square function and $e^{-1}\leq1/2$,
\begin{align*}
    (q+(1-q)e^{-1/2})^{2}\leq q+(1-q)e^{-1}\leq\frac{1+q}{2}.
\end{align*}
Consequently,
\begin{align*}
    \EE_A[r_A^{K+1}]\leq\bigg(\frac{1+q}{2}\bigg)^{K}=e^{-\beta_q K},
\end{align*}
where $\beta_q=\log(2/(1+q))>0$. This completes the proof.
\end{proof}

\subsection{Total variation and the choice of degree}
Write
\begin{align*}
    \tilde{\cQ}_i=\cQ(\tilde{\cP}_i),\qquad\cQ_i=\cQ(\cP_i),\qquad i\in\{0,1\}.
\end{align*}
The mask and label are observed and have the same joint law in both problems. Averaging the conditional distances from Lemma~\ref{lm:contraction-under-erasure} and applying Cauchy–Schwarz gives
\begin{align}
    \operatorname{TV}(\tilde{\cQ}_0,\tilde{\cQ}_1)&=\frac{1}{2}\EE_{A,Y}\|T_{\sqrt{r_A}}f_Y\|_1\leq\frac{1}{2}(\EE_{A,Y}\|T_{\sqrt{r_A}}f_Y\|_2^2)^{1/2} \notag\\
    &\leq\frac{1}{2\sqrt{\gamma\sqrt{n}}}\exp\bigg(\frac{B^2}{4\tau^2}-\frac{\beta_q K}{2}\bigg),\label{ineq:auxiliary-TV}
\end{align}
where the last step also uses Lemma~\ref{lm:difference}.

We next account for the conditioning $\cP_i=\tilde{\cP}_i(\,\cdot\mid\cE)$, where $\cE=\{\|\bW\|_2\leq1/2\}$. Let
\begin{align*}
    \rho:=\tilde{\cP}_0(\cE^c)=\tilde{\cP}_1(\cE^c).
\end{align*}
These probabilities agree because $\bW$ has the same auxiliary distribution in both worlds.

Since $\bW\sim N(\zero,\tau^2(\Ib_n-\ab\ab^\top))$ and $\|\ab\|_2=1$, its norm has the same distribution as $\tau\|\bxi\|_2$, where $\bxi\sim N(\zero,\Ib_{n-1})$. The standard Gaussian norm concentration inequality gives
\begin{align*}
    \Pr\big[\|\bxi\|_2\geq\sqrt{n-1}+t\big]\leq e^{-t^2/2},\qquad t\geq0.
\end{align*}
Using $\tau=1/(16\sqrt n)$, we obtain
\begin{align*}
    \rho=\Pr\{\|\bxi\|_2>8\sqrt n\}\leq e^{-49n/2}\leq e^{-15n}.
\end{align*}
The decomposition
\begin{align*}
    \tilde{\cP}_i=(1-\rho)\cP_i+\rho\tilde{\cP}_i(\,\cdot\mid\cE^c)
\end{align*}
shows that the auxiliary distribution differs from $\cP_i$ only through a mixture component of mass $\rho$. Since the mask is independent of the clean example, conditioning on $\cE$ or $\cE^c$ leaves the masking procedure unchanged. Thus, by the law of total probability,
\begin{align*}
    \tilde{\cQ}_i=(1-\rho)\cQ_i+\rho\cQ\big(\tilde{\cP}_i(\,\cdot\mid\cE^c)\big).
\end{align*}
Subtracting $\cQ_i$ gives
\begin{align*}
    \operatorname{TV}(\cQ_i,\tilde{\cQ}_i)=\rho\operatorname{TV}\Big(\cQ_i,\cQ\big(\tilde{\cP}_i(\,\cdot\mid\cE^c)\big)\Big)\leq\rho\leq e^{-15n}.
\end{align*}
The triangle inequality consequently gives
\begin{align}
    \operatorname{TV}(\cQ_0,\cQ_1)\leq\operatorname{TV}(\tilde{\cQ}_0,\tilde{\cQ}_1)+2e^{-15n}.\label{ineq:truncated-TV}
\end{align}

It remains to choose the parameters. In \eqref{ineq:auxiliary-TV}, erasure contributes the negative exponent $-\beta_qK/2$, while the reference norm contributes the positive exponent $B^2/(4\tau^2)$. We choose $K$ so that the latter is at most $\beta_qK/8$. Recall that $\beta_q=\log(2/(1+q))\in(0,\log2)$.
Set
\begin{align}
    0<\gamma\leq\frac{\sqrt{\beta_q}}{4096},\qquad K=\bigg\lfloor\frac{\beta_q^{1/4}}{32\sqrt\gamma}\bigg\rfloor,\qquad n=2K,\qquad d_0=n+1.\label{eq:final-parameters}
\end{align}
The restriction on $\gamma$ implies $\beta_q^{1/4}/(32\sqrt\gamma)\geq2$, so $K\geq2$. Also, $K\leq1/(32\sqrt\gamma)$ and $\gamma<1/8$, which verify condition \eqref{cond}.

Using $K\geq1$ and the upper bound on $K$, we obtain
\begin{align*}
    B=16\gamma K^2+\gamma/4\leq32\gamma K^2\leq\frac{\sqrt{\beta_q}}{32}.
\end{align*}
Moreover, $\tau^{-2}=256n=512K$, and hence
\begin{align*}
    \frac{B^2}{4\tau^2}=128KB^2\leq\frac{\beta_qK}{8}.
\end{align*}
Combining this inequality with \eqref{ineq:auxiliary-TV} and \eqref{ineq:truncated-TV} gives
\begin{align}
    \operatorname{TV}(\cQ_0,\cQ_1)\leq\frac1{2\sqrt{\gamma\sqrt n}}e^{-3\beta_qK/8}+2e^{-30K}\leq3\gamma^{-1/2}e^{-\beta_qK/4}.\label{ineq:final-TV}
\end{align}
This bounds the total variation distance between the full erased observation laws of the bounded distributions.

\subsection{Accuracy, confidence, and completion of the proof}\label{app:B.6}
We obtain the dependence on $\epsilon$ by mixing each hard instance with a common labeled point $(\xb_{\mathrm e},y_{\mathrm e})=((0,\ab),+1)$, as in standard PAC lower bounds (See \citet[proof of Theorem~1]{ehrenfeucht1989general}). For $0<\epsilon\leq1/16$, set
\begin{align*}
    \lambda=8\epsilon,\qquad\cP_i^\lambda=\lambda\cP_i+(1-\lambda)\delta_{(\xb_{\mathrm e},y_{\mathrm e})},\qquad\cQ_i^\lambda=\cQ(\cP_i^\lambda).
\end{align*}

\begin{lemma}[Accuracy and confidence]\label{lm:testing}
For $0<\delta<1/2$, any (randomized) learner that uses at most $N$ independent erased samples and achieves error at most $\epsilon$ with probability at least $1-\delta$ under each $\cP_i^\lambda$ must satisfy
\begin{align*}
    Nt\geq\frac1{16\epsilon}\log\frac1{2\delta},\qquad t:=\operatorname{TV}(\cQ_0,\cQ_1).
\end{align*}
\end{lemma}
\begin{proof}[Proof of Lemma~\ref{lm:testing}.]
By Lemma~\ref{lm:geometry}, both mixtures are supported on the unit ball and retain margin $\gamma$. Moreover, every binary classifier $f$ satisfies
\begin{align*}
    \operatorname{err}_{\cP_0^\lambda}(f)+\operatorname{err}_{\cP_1^\lambda}(f)\geq\lambda\big(\operatorname{err}_{\cP_0}(f)+\operatorname{err}_{\cP_1}(f)\big)>\frac{\lambda}{4}=2\epsilon.
\end{align*}
Thus no classifier has error at most $\epsilon$ under both mixtures.

Since erasure preserves mixtures, the common component cancels:
\begin{align*}
    \cQ_0^\lambda-\cQ_1^\lambda=\lambda(\cQ_0-\cQ_1),\qquad\operatorname{TV}(\cQ_0^\lambda,\cQ_1^\lambda)=\lambda t.
\end{align*}
By the coupling characterization of total variation, one observation from each law can be jointly sampled so that they agree with probability $1-\lambda t$. Taking $N$ independent copies of this coupling gives two training sets $\mathcal D_0,\mathcal D_1$ with the correct marginal laws and
\begin{align*}
    \Pr[\cD_0=\cD_1]=(1-\lambda t)^N.
\end{align*}

Run the learner on these two training sets using the same internal random seed, chosen independently of the data, and denote its outputs by $f_0,f_1$. On the event $\cD_0=\cD_1$, the outputs are identical. Since no classifier is $\epsilon$-accurate in both worlds, at least one of these outputs must have error greater than $\epsilon$. Therefore,
\begin{align*}
    (1-\lambda t)^N\leq\Pr\big[\operatorname{err}_{\cP_0^\lambda}(f_0)>\epsilon\big]+\Pr\big[\operatorname{err}_{\cP_1^\lambda}(f_1)>\epsilon\big]\leq2\delta.
\end{align*}
Finally, $0\leq\lambda t\leq1/2$, so $\log(1-\lambda t)\geq-2\lambda t$ gives
\begin{align*}
    2\delta\geq(1-\lambda t)^N\geq e^{-2\lambda tN}=e^{-16\epsilon tN}.
\end{align*}
Taking logarithms proves the claim.
\end{proof}

Now we are ready to prove Theorem~\ref{thm:lower-bound}.
\begin{proof}[Proof of Theorem~\ref{thm:lower-bound}.]
Use the distributions constructed above with parameters~\ref{eq:final-parameters}. The mixtures $\cP_i^\lambda$ satisfy the theorem's support and margin requirements. Combining Lemma~\ref{lm:testing} with \eqref{ineq:final-TV} yields
\begin{align}
    N\geq\frac{\sqrt\gamma}{48\epsilon}\exp\bigg(\frac{\beta_qK}{4}\bigg)\log\frac{1}{2\delta}\geq\frac{\sqrt\gamma}{48\epsilon}\exp\bigg(\frac{\beta_q^{5/4}}{256\sqrt\gamma}\bigg)\log\frac{1}{2\delta}.\label{ineq:sample-bound}
\end{align}
The second inequality follows from $K\geq\beta_q^{1/4}/(64\sqrt\gamma)$, using $\lfloor x\rfloor\geq x/2$ for $x\geq2$.

Put $a_q=\beta_q^{5/4}/256$. For sufficiently small $\gamma$, depending only on $q$,
\begin{align*}
    \sqrt\gamma\,e^{a_q/\sqrt\gamma}\geq e^{a_q/(2\sqrt\gamma)},
\end{align*}
because $\sqrt\gamma\log(1/\gamma)\to0$ as $\gamma\to0$. An explicit sufficient choice is
\begin{align*}
    0<\gamma\leq\gamma_q:=\frac{a_q^2}{16\log^2(4/a_q)}=\frac{\beta_q^{5/2}}{2^{20}\log^2(1024/\beta_q^{5/4})}.
\end{align*}
Consequently, \eqref{ineq:sample-bound} implies
\begin{align*}
    N\geq\frac{c_q}{\epsilon}\exp\bigg(\frac{c_q}{\sqrt\gamma}\bigg)\log\frac{1}{\delta}
\end{align*}
for a suitable constant $c_q>0$.

Finally, the construction uses dimension
\begin{align*}
    d_0=2K+1\leq\bigg(1+\frac{\beta_q^{1/4}}{16}\bigg)\gamma^{-1/2}=:C_q\gamma^{-1/2}.
\end{align*}
For every $d\geq\lceil C_q\gamma^{-1/2}\rceil$, append zero coordinates to the inputs and separators. This preserves the norms, margins, and classification errors. The added masked values are always zero, while their mask bits have a common independent law in both worlds. Thus the observation total variation is unchanged, and the same lower bound holds in every such dimension.
\end{proof}

\begin{proof}[Proof of Corollary~\ref{cor}]
Fix $q\in(0,1)$, set $\epsilon=1/16$ and $\delta=1/3$. We first prove the upper bound. If $d\geq\gamma^{-1/2}$, Theorem~\ref{thm:erased} gives a proper learner using $\exp(O_q(s))$ examples and time $\operatorname{poly}(d,N)$. Otherwise, suppose $d<\gamma^{-1/2}$, so $s=d$.

Let $n=\lceil Ad\rceil$ for a sufficiently large absolute constant $A$. Since homogeneous halfspaces in $\RR^d$ have $VC$ dimension $d$, the realizable VC bound \citep{blumer1989learnability} implies that, with probability at least $5/6$ over $n$ independent clean samples, every consistent halfspace has error at most $1/16$. Draw $N=\lceil 2nq^{-d}\rceil$ erased labeled examples and let $B$ count those with all coordinates retained. Then $B\sim\operatorname{Binomial}(N,q^d)$ and $\mu=\EE[B]\geq 2n$. By Chernoff bound,
\begin{align*}
    \Pr(B<n)\leq\Pr(B\leq\mu/2)\leq e^{-\mu/8}\leq e^{-n/4}\leq1/6.
\end{align*}

If $B<n$, return any fixed halfspace. Otherwise, retain the first $n$ complete examples and return a consistent halfspace. Conditional on any sequence of masks with $B\geq n$, the retained indices are fixed and the corresponding examples are independent draws from the clean labeled distribution. Thus the probability of error exceeding $1/16$ is at most $\Pr(B<n)+1/6\leq1/3$.

To implement the consistency step, denote the retained examples by $\{(\xb_i,y_i)\}_{i=1}^{n}$ and consider the polytope
\begin{align*}
    P=\{\wb\in[-1,1]^d:y_i\langle\wb,\xb_i\rangle\geq\gamma,\,\forall i\in[n]\}.
\end{align*}
The polytope is bounded and contains $\wb^*$. Every vertex of the polytope is uniquely determined by some $d$ linearly independent constraints from the $n+2d$ constraints. Thus we can find a feasible $\wb$ by enumerating all sets of $d$ linearly independent constraints, solving the corresponding equalities, and checking feasibility. Returning $\wb/d$ preserves all signs and gives $\|\wb/d\|_2\leq1$. The total arithmetic cost is
\begin{align*}
    O(Nd)+{n+2d\choose d}\operatorname{poly}(d)\leq O(Nd)+2^{O(d)}=\operatorname{poly}_q(d,N).
\end{align*}
Also $N=\exp(O_q(d))$. 

Now we show the lower bound. Let $c_q, C_q,\gamma_q$ as in Theorem~\ref{thm:lower-bound}, increasing $C_q$ to one if necessary. For $s\geq C_q/\sqrt{\gamma_q}$, set $\gamma'=(C_q/s)^2$. Then
\begin{align*}
    \gamma\leq s^{-2}\leq\gamma'\leq\gamma_q,\qquad C_q/\sqrt{\gamma'}=s\leq d.
\end{align*}
Every distribution with margin at least $\gamma'$ also has margin at least $\gamma$. Hence Theorem~\ref{thm:lower-bound} gives
\begin{align*}
    N(d,\gamma)\geq N(d,\gamma')\geq 16c_q\log(3)\exp\bigg(\frac{c_q}{C_q}s\bigg)=\exp(\Omega_q(s)),
\end{align*}
which holds for randomized, improper learners with unrestricted computation, completing the proof.
\end{proof}

\newpage
\section{Proof of Theorem~\ref{thm:unlabeled}}\label{app:clean-unlabeled}

We give a complete analysis of the algorithm using clean unlabeled and erased labeled samples. Throughout, $q,\gamma\in(0,1]$, $\epsilon,\delta\in(0,1/2]$, and $\cD$ is supported on $\mathbb{B}_d=\{\xb\in\RR^d:\|\xb\|_2\leq1\}$. There is a fixed vector $\wb^*$ with $\|\wb^*\|_2=1$ such that
\begin{align*}
    y=\sign(\langle\wb^*,\xb\rangle),
    \qquad y\langle\wb^*,\xb\rangle\geq\gamma.
\end{align*}
We take $\sign(0)=+1$. For simplicity of the notation, we write
\begin{align*}
    \operatorname{err}_{\cD}(\wb)=\Pr_{(\xb,y)}[\sign(\langle\wb,\xb\rangle)\neq y]=\Pr_{\xb\sim\cD}[\sign(\langle\wb,\xb\rangle)\neq\sign(\langle\wb^*,\xb\rangle)].
\end{align*}

\subsection{Samples and algorithm}
Let $\xb'_1,\ldots,\xb'_N,\xb_1,\ldots,\xb_N$ be independent draws from $\cD$, and let $y_t=\sign(\langle\wb^*,\xb_t\rangle)$. Independently of these inputs, draw independent $m_{t,j}\sim\operatorname{Bernoulli}(q)$ with $j\in[d]$ and set $\zb_t=\mb_t\odot\xb_t$. The learner observes the clean unlabeled inputs $(\xb'_t)_{t=1}^N$ and the erased labeled samples $(\mb_t,\zb_t,y_t)_{t=1}^N$.

Define 
\begin{align*}
    \phi_\gamma(s)=\max\{\gamma,|s|\},\qquad \ell_\gamma(s)=\phi_\gamma(s)-s,
\end{align*}
and
\begin{align}
    L(\wb)&=\EE[\ell_\gamma(y\langle\wb,\xb\rangle)]=\EE[\phi_\gamma(\langle\wb,\xb\rangle)]-\langle\wb,\EE[y\xb]\rangle,\label{eq:loss}\\
    a_\gamma(s)&=\sign(s)\ind\{|s|>\gamma\}.\notag
\end{align}
Algorithm~\ref{alg:clean-unlabeled} uses the projection $\Pi_{\mathbb{B}_d}(v)=v/\max\{1,\|v\|_2\}$. All iterates and their average lie in $\mathbb{B}_d$.

\begin{algorithm2e}[htbp]
\caption{Learning with clean unlabeled and erased labeled samples}
\label{alg:clean-unlabeled}
\SetAlgoNoLine
\SetAlgoLongEnd
\DontPrintSemicolon
\LinesNumbered

\KwIn{$q,\gamma\in(0,1]$, $\epsilon,\delta\in(0,1/2]$ and the two independent sample streams.}
$\wb_1\gets\zero,\vb\gets\zero,\eta\gets\sqrt{q}/(2\sqrt{N})$,\;

\For{$t=1,\ldots,N$}{
    Read a fresh clean unlabeled sample $\xb_t'$ and an erased labeled sample $(\mb_t,\zb_t,y_t)$.\; 
    $\hat{\gb}_t\gets a_\gamma(\langle\wb_t,\xb_t'\rangle)\xb_t'-y_t\zb_t/q$.\;
    $\vb\gets\vb+\wb_t$.\;
    $\wb_{t+1}\gets\Pi_{\mathbb{B}_d}(\wb_t-\eta\hat{\gb}_t)$.\;
}
\KwRet{$\hat{\wb}\gets\vb/N$.}\;
\end{algorithm2e}

We will show that
\begin{align}
    N\geq\bigg\lceil\frac{144\log(2/\delta)}{q\gamma^2\epsilon^2}\bigg\rceil\label{def:sample}
\end{align}
suffices for $\operatorname{err}_{\cD}(\hat{\wb})\leq\epsilon$ with probability at least $1-\delta$.
\subsection{The loss and stochastic subgradient}

\begin{lemma}[Error bound]\label{lm:error-bound}
The loss function $L$ in \eqref{eq:loss} is convex and nonnegative. For every $\wb\in\mathbb{B}_d$, $\gamma\cdot\operatorname{err}_\cD(\wb)\leq L(\wb)$. Moreover, $L(\wb^*)=0$ and $L(\zero)=\gamma$.
\end{lemma}
\begin{proof}[Proof of Lemma~\ref{lm:error-bound}.]
The identity
\begin{align*}
    \ell_\gamma(s)=\max\{0,\gamma-s,-2s\}=(\gamma-s)_{+}+(-\gamma-s)_{+}
\end{align*}
shows that $\ell_\gamma$ is convex and nonnegative. Thus $L$ is convex and nonnegative as an expectation of convex, nonnegative functions of $\wb$. Since for $s\geq\gamma$ the loss $\ell_\gamma(s)$ is zero, the margin assumption therefore gives $L(\wb^*)=0$. A classification mistake implies $y\langle\wb,\xb\rangle\leq0$, while for $s\leq0$ the loss $\ell_\gamma(s)\geq\gamma$. Consequently, 
\begin{align*}
    \ell_\gamma(y\langle\wb,\xb\rangle)\geq\gamma\ind\{\sign(\langle\wb,\xb\rangle)\neq y\}.
\end{align*}
Taking expectations proves the error bound. Finally, $\ell_\gamma(0)=\gamma$ gives $L(\zero)=\gamma$.
\end{proof}

Let $\cF_t=\sigma(\xb'_s,\mb_s,\zb_s,y_s:1\leq s\leq t)$, with $\cF_0$ trivial, and write $\EE_{t-1}$ for conditional expectation given $\cF_{t-1}$. Then $\wb_t$ is $\cF_{t-1}$-measurable and the two observations used at time $t$ are independent of $\cF_{t-1}$.

\begin{lemma}[Unbiased subgradient and moment bounds]\label{lm:subgradient}
For every $t$, the vector
\begin{align*}
    \bar{\gb}_t:=\EE_{t-1}\hat{\gb}_t=\EE_{\xb\sim\cD}[a_\gamma(\langle\wb_t,\xb\rangle)\xb]-\EE[y\xb],
\end{align*}
belongs to $\partial L(\wb_t)$, and
\begin{align*}
    \EE_{t-1}\|\hat{\gb}_t\|_2^2\leq\frac{4}{q},\qquad\|\hat{\gb}_t\|_2\leq\frac{2}{q}.
\end{align*}
\end{lemma}
\begin{proof}[Proof of Lemma~\ref{lm:subgradient}.]
For an erased sample $(\mb,\zb,y)$, conditioning on its clean pair $(\xb,y)$ and using the independence of the mask gives
\begin{align*}
    \EE_{\mb}\bigg[\frac{y\zb}{q}\bigg|\xb,y\bigg]=y\xb,\qquad\EE_{\mb}\bigg[\Big\|\frac{y\zb}{q}\Big\|_2^2\bigg|\xb,y\bigg]=\frac{1}{q^2}\sum_{j=1}^{d}\EE[m_j]\xb_j^2=\frac{\|\xb\|_2^2}{q}.
\end{align*}
Averaging $\xb,y$ gives
\begin{align}
    \EE\bigg[\frac{y\zb}{q}\bigg]=\EE[y\xb],\qquad\EE\bigg[\Big\|\frac{y\zb}{q}\Big\|_2^2\bigg]\leq\frac{1}{q}.\label{ineq:variance}
\end{align}
Together with freshness of the two sample streams, this proves the formula for $\bar{\gb}_t$.

Since $a_\gamma(s)\in\partial\phi_\gamma(s)$, the subgradient inequality gives, for every $\vb\in\mathbb B_d$,
\begin{align*}
    \phi_\gamma(\langle\vb,\xb\rangle)\geq\phi_\gamma(\langle\wb_t,\xb\rangle)+a_\gamma(\langle\wb_t,\xb\rangle)\langle\vb-\wb_t,\xb\rangle.
\end{align*}
Taking expectation over $\xb$ yields for every $\vb\in\mathbb{B}_d$,
\begin{align*}
    L(\vb)\geq L(\wb_t)+\langle\bar{\gb}_t,\vb-\wb_t\rangle,
\end{align*}
so $\bar{\gb}_t\in\partial L(\wb_t)$.

Finally, $|a_\gamma|\leq1$, $\|\xb_t'\|_2\leq1$, and $\|\zb_t\|_2\leq 1$ imply $\|\hat{\gb}_t\|_2\leq1+1/q\leq 2/q$. Using $\|\ub-\vb\|_2^2\leq 2\|\ub\|_2^2+2\|\vb\|_2^2$ and \eqref{ineq:variance},
\begin{align*}
    \EE_{t-1}\|\hat{\gb}_t\|_2^2\leq 2\EE_{t-1}\big\|a_\gamma(\langle\wb_t,\xb_t'\rangle)\xb_t'\big\|_2^2+2\EE_{t-1}\big[\|y_t\zb_t/q\|_2^2\big]\leq 2+\frac{2}{q}\leq\frac{4}{q}.
\end{align*}
\end{proof}

\subsection{Optimization in expectation}
Define
\begin{align*}
    D_t=\langle\bar{\gb}_t-\hat{\gb}_t,\wb_t-\wb^*\rangle.
\end{align*}
Then $(D_t)_{t=1}^{N}$ is a martingale difference sequence with $(\cF_t)_{t=0}^{N}$.
\begin{lemma}[Optimization bound]\label{lm:opt}
For the iterates of Algorithm~\ref{alg:clean-unlabeled},
\begin{align}
    L(\hat{\wb})\leq\frac{1}{2\eta N}+\frac{\eta}{2N}\sum_{t=1}^{N}\|\hat{\gb}_t\|_2^2+\frac{1}{N}\sum_{t=1}^{N}D_t.\label{ineq:loss-bound}
\end{align}
In particular, with step size $\eta=\sqrt{q}/(2\sqrt{N})$,
\begin{align*}
    \EE[L(\hat{\wb})]\leq\frac{2}{\sqrt{qN}}.
\end{align*}
\end{lemma}
\begin{proof}[Proof of Lemma~\ref{lm:opt}.]
Euclidean projection onto $\mathbb{B}_d$ satisfies $\|\Pi_{\mathbb{B}_d}(\vb)-\ub\|_2\leq\|\vb-\ub\|_2$ for $\ub\in\mathbb{B}_d$. Applying this to the update gives
\begin{align}
    2\eta\langle\hat{\gb}_t,\wb_t-\wb^*\rangle\leq\|\wb_t-\wb^*\|_2^2-\|\wb_{t+1}-\wb^*\|_2^2+\eta^2\|\hat{\gb}_t\|_2^2\label{ineq:inner-product}
\end{align}
By Lemma~\ref{lm:subgradient}, we have
\begin{align*}
    L(\wb_t)-L(\wb^*)\leq\langle\bar{\gb}_t,\wb_t-\wb^*\rangle.
\end{align*}
Lemma~\ref{lm:error-bound} then gives
\begin{align}
    L(\wb_t)\leq\langle\bar{\gb}_t,\wb_t-\wb^*\rangle=\langle\hat{\gb}_t,\wb_t-\wb^*\rangle+D_t.\label{ineq:loss}
\end{align}
Consequently, summing \eqref{ineq:inner-product}, \eqref{ineq:loss} over $t$ and using $\|\wb_1-\wb^*\|_2^2=1$ give
\begin{align*}
    \frac{1}{N}\sum_{t=1}^{N}L(\wb_t)\leq\frac{1}{2\eta N}+\frac{\eta}{2N}\sum_{t=1}^{N}\|\hat{\gb}_t\|_2^2+\frac{1}{N}\sum_{t=1}^{N}D_t.
\end{align*}
Convexity gives $L(\hat{\wb})\leq N^{-1}\sum_t L(\wb_t)$. Taking expectations, $\EE D_t=0$ and Lemma~\ref{lm:subgradient} imply
\begin{align*}
    \EE[L(\hat{\wb})]\leq\frac{1}{2\eta N}+\frac{2\eta}{q}=\frac{2}{\sqrt{qN}}.
\end{align*}
\end{proof}

\subsection{High-probability guarantee}
\begin{lemma}[Concentration of the output loss]\label{lm:concentration}
For $N\geq 3\log(2/\delta)/q$, 
\begin{align*}
    L(\hat{\wb})\leq12\sqrt{\frac{\log(2/\delta)}{qN}}
\end{align*}
with probability at least $1-\delta$.
\end{lemma}
\begin{proof}[Proof of Lemma~\ref{lm:concentration}.]
We control the two random sums in \eqref{ineq:loss-bound}. First, let $B_t=\|\zb_t\|_2^2$. $B_t$ are independent, take values in $[0,1]$, and satisfy  $\EE B_t=q\EE\|\xb_t\|_2^2\leq q$. For $s\geq0$, convexity of the exponential gives
\begin{align*}
    \EE[e^{sB_t}]\leq1+(e^s-1)\EE B_t\leq\exp(q(e^s-1)).
\end{align*}
By independence and Markov's inequality applied to $e^{s\sum_t B_t}$, setting $s=\log2$ yields
\begin{align*}
    \Pr\bigg[\sum_{t=1}^N B_t>2qN\bigg]\leq\exp(-(2\log2-1)qN)\leq e^{-qN/3}.
\end{align*}
On the complementary event,
\begin{align}
    \frac{1}{N}\sum_{t=1}^N\|\hat{\gb}_t\|_2^2&\leq \frac{2}{N}\sum_{t=1}^N\big\|a_\gamma(\langle\wb_t,\xb_t'\rangle)\xb_t'\big\|_2^2+\frac{2}{N}\sum_{t=1}^N\big\|y_t\zb_t/q\big\|_2^2\notag\\
    &\leq2+\frac{2}{q^2N}\sum_{t=1}^N B_t \leq 2+\frac4q\leq\frac6q.\label{ineq:sum-norm}
\end{align}
Next, since $\|\wb_t-\wb^*\|_2\leq2$, Lemma~\ref{lm:subgradient} gives
\begin{align*}
    \EE_{t-1}[D_t^2]\leq 4\EE_{t-1}[\|\hat{\gb}_t-\bar{\gb}_t\|_2^2]\leq 4(\EE_{t-1}\|\hat{\gb}_t\|_2^2-\|\bar{\gb}_t\|_2^2)\leq\frac{16}{q}.
\end{align*}
Also, $\|\bar{\gb}_t\|_2\leq\EE_{t-1}\|\hat{\gb}_t\|_2\leq2/q$, so $|D_t|\leq2(\|\hat{\gb}_t\|_2+\|\bar{\gb}_t\|_2)\leq 8/q$. We use the following scalar form of Freedman’s inequality \citep{freedman1975tail}: if martingale differences $D_t$ satisfy $D_t\leq R$ almost surely and $\sum_t\EE_{t-1}D_t^2\leq V$ almost surely, then for $u>0$,
\begin{align*}
    \Pr\bigg[\sum_t D_t>\sqrt{2Vu}+\frac{2Ru}{3}\bigg]\leq e^{-u}.
\end{align*}
Applying it with $R=8/q$, $V=16N/q$, and $u=\log(2/\delta)$ gives
\begin{align}
    \frac{1}{N}\sum_{t=1}^{N}D_t\leq\sqrt{\frac{32\log(2/\delta)}{qN}}+\frac{16\log(2/\delta)}{3qN}\label{ineq:sum-sq-inner-product}
\end{align}
with probability at least $1-\delta/2$.

Since $N\geq 3\log(2/\delta)/q$, the events \eqref{ineq:sum-norm} and \eqref{ineq:sum-sq-inner-product} hold together with probability at least $1-e^{-qN/3}-e^{-u}\geq 1-\delta$. On their intersection, \eqref{ineq:loss-bound} and the chosen step size imply
\begin{align*}
    L(\hat{\wb})\leq\frac{5}{2\sqrt{qN}}+\sqrt{\frac{32\log(2/\delta)}{qN}}+\frac{16\log(2/\delta)}{3qN}\leq 12\sqrt{\frac{\log(2/\delta)}{qN}},
\end{align*}
where we used $\log(2/\delta)\geq 1$ and $\log(2/\delta)/(qN)\leq1/3$. This proves the stated probability bound.
\end{proof}

Now we are ready to show our learning guarantee.

\begin{proof}[Proof of Theorem~\ref{thm:unlabeled}]
The choice \eqref{def:sample} ensures $N\geq 3\log(2/\delta)/q$ and by Lemma~\ref{lm:concentration}, 
\begin{align*}
    L(\hat{\wb})\leq\gamma\epsilon
\end{align*}
with probability at least $1-\delta$. Lemma~\ref{lm:error-bound} then gives
\begin{align*}
    \operatorname{err}_{\cD}(\hat{\wb})\leq\epsilon. 
\end{align*}
Each iteration uses one example from each stream and performs an inner product, a vector update, and a Euclidean projection, all in $O(d)$ arithmetic operations. The algorithm therefore has the stated $O(dN)$ running time.
\end{proof}

\section{Necessity of the margin assumption}\label{app:margin-free}
The two hard instances in Section~\ref{sec4} have identical label correlations but different input distributions, allowing clean unlabeled examples to distinguish them. Here we construct two instances with identical input distributions whose target halfspaces disagree everywhere, yet induce nearly indistinguishable observation laws whenever at least one coordinate is erased.
\begin{lemma}[Lower bound without a margin assumption]
\label{lm:margin-free}
For every $d\geq 2$ and $q\in(0,1)$, there exist a distribution $\cD$ supported on $\mathbb B_d$ and two halfspaces such that any learner achieving classification error strictly below $1/2$ with probability at least $2/3$ under either target requires $\Omega(q^{-d})$ erased labeled examples.
\end{lemma}
\begin{proof}[Proof of Lemma~\ref{lm:margin-free}.]
Let $U_1,\cdots,U_{d-1}$ be independent uniform random variables on $[-1,1]$ and let $S$ be an independent uniform sign. For $\eta\in(0,1)$, let $\cD$ be the distribution of
\begin{align*}
    \xb=\frac{1}{2d}\Bigg(U_1,\ldots,U_{d-1},-\sum_{i=1}^{d-1}U_i+\eta S\Bigg).
\end{align*}
Clearly, $\|\xb\|_2\leq 1$. Consider the two unit vectors $\wb_0=\one/\sqrt{d}$ and $\wb_1=-\wb_0$. Since
\begin{align*}
    \langle\wb_0,\xb\rangle=\frac{\eta S}{2d^{3/2}}.
\end{align*}
the corresponding labels are $y_0=S$ and $y_1=-S$. Thus the two instances have identical input distributions but disagree on every input.

Let $\cQ_i$ denote the law of an erased labeled example under instance $i$, and let $\cQ_i^A$ denote its conditional law given that the retained coordinate set is $A\subseteq[d]$. We claim that for every $A\neq[d]$,
\begin{align*}
    \operatorname{TV}(\cQ_0^A,\cQ_1^A)\leq\eta.
\end{align*}
If $d\notin A$, the observed coordinates are independent of $S$, so the two laws coincide. Otherwise, fix some $j\in[d-1]\setminus A$. Consider revealing all $U_i$ for $i\neq j$ in addition to the observed coordinates. Write $\bU_{-j}=(U_i)_{i\in[d-1]\setminus\{j\}}$ and 
\begin{align*}
    T:=2d x_d+\sum_{\substack{i\in[d-1]\\i\neq j}}U_i=-U_j+\eta S.
\end{align*}
Since the original observation is a deterministic function of $(\bU_{-j},T,y)$, the data processing inequality gives
\begin{align*}
    \operatorname{TV}(\cQ_0^A,\cQ_1^A)\leq\operatorname{TV}\big(\cL_0(\bU_{-j},T,y),\cL_1(\bU_{-j},T,y)\big)=\operatorname{TV}\big(\cL_0(T,y),\cL_1(T,y)\big),
\end{align*}
where the equality follows since $\bU_{-j}$ is independent of $(T,y)$ and identically distributed under both instances.

For each $b\in\{\pm1\}$, we have
\begin{align*}
    \cL_0(T\mid y=b)=\operatorname{Unif}[-1+\eta b,1+\eta b],\qquad\cL_1(T\mid y=b)=\operatorname{Unif}[-1-\eta b,1-\eta b]
\end{align*}
The two intervals have length $2$ and overlap in an interval of length $2-2\eta$. Consequently,
\begin{align*}
    \operatorname{TV}\big(\cL_0(T\mid y=b),\cL_1(T\mid y=b)\big)=1-\frac{2-2\eta}{2}=\eta.
\end{align*}
Since $y$ is uniform under both instances, we conclude that
\begin{align*}
    \operatorname{TV}(\cQ_0^A,\cQ_1^A)\leq\frac{1}{2}\sum_{b\in\{\pm1\}}\operatorname{TV}\big(\cL_0(T\mid y=b),\cL_1(T\mid y=b)\big)=\eta.
\end{align*}

Averaging over the retained coordinate set gives
\begin{align*}
    \operatorname{TV}(\cQ_0,\cQ_1)\leq q^{-d}+(1-q^d)\eta\leq q^d+\eta.
\end{align*}
Taking $\eta=q^d$, we obtain
\begin{align*}
    \operatorname{TV}(\cQ_0^{\otimes N},\cQ_1^{\otimes N})\leq N\operatorname{TV}(\cQ_0,\cQ_1)\leq 2Nq^d.
\end{align*}
Finally, since the two targets disagree everywhere, no classifier can achieve error strictly below $1/2$ under both instances. Hence a learner succeeding with probability at least $2/3$ under each instance distinguishes the two observation laws with probability at least $2/3$. It follows that
\begin{align*}
    \frac{1}{3}\leq\operatorname{TV}(\cQ_0^{\otimes N},\cQ_1^{\otimes N})\leq 2Nq^d,
\end{align*}
which gives $N\geq q^{-d}/6$.
\end{proof}

\end{document}